\documentclass{article}
\PassOptionsToPackage{table}{xcolor}
\usepackage{microtype}
\usepackage{graphicx}
\usepackage{subcaption}
\usepackage{booktabs} 

\usepackage{hyperref}

\usepackage[preprint]{icml2027}

\usepackage{amsmath}
\usepackage{amssymb}
\usepackage{mathtools}
\usepackage{amsthm}
\usepackage{mathrsfs}
\usepackage[capitalize,noabbrev]{cleveref}

\theoremstyle{plain}

\theoremstyle{definition}

\theoremstyle{remark}

\graphicspath{{fig/}}

\icmltitlerunning{KKT-Inspired Learning for Balancing Safety and Progress in Driving Planners}

\begin{document}
\twocolumn[
  \icmltitle{KKT-Inspired Learning for Balancing Safety and Progress in Driving Planners}

\begin{icmlauthorlist}
    \icmlauthor{Lechen Hu}{aff1,aff2}
    \icmlauthor{Zhengxian Chen}{aff2}
    \icmlauthor{Maolin Wang}{aff3}
    \icmlauthor{Maoyuan Li}{aff4}
    \icmlauthor{Zhirong Liang}{aff1}
    \icmlauthor{Mingxuan Zhang}{aff1}
    \icmlauthor{Jun Li}{aff2}
\end{icmlauthorlist}

\icmlaffiliation{aff1}{
    Hangzhou International Innovation Institute,
    Beihang University
}

\icmlaffiliation{aff2}{
    School of Vehicle and Mobility,
    Tsinghua University
}

\icmlaffiliation{aff3}{
    City University of Hong Kong
}

\icmlaffiliation{aff4}{
    Beihang University
}

\icmlkeywords{Autonomous Driving, KKT,
Trajectory Planning}

\vskip 0.3in
]
\printAffiliationsAndNotice{}

\begin{abstract}
End-to-end driving planners predominantly rely on imitation
learning, which implicitly entangles safety, progress, and
other driving objectives within expert trajectories.
Motivated by the distinct roles of safety constraints and
progress optimization, we propose an asymmetric learning
framework that combines explicit physical safety supervision
with imitation learning.
Inspired by the first-order structure of constrained optimization,
we establish gradient-oriented design principles for safety
penalties---boundary sensitivity, far-field gradient decay,
and bounded constraint activation---and construct continuous,
physically grounded penalties with state-dependent optimization
behavior.
For progress, we transfer coordinated safety--progress behaviors
from offline scored trajectories, selecting near-optimal targets
that minimize initial imitation discrepancy within a bounded
quality tolerance.
Controlled experiments reveal a positive interaction between
explicit safety supervision and near-optimal expert learning,
without additional network parameters or inference overhead.
On NAVSIM, our supervised lightweight planning head achieves
92.3 PDMS, the highest among compared single-view direct
planners.Code is available at \url{https://github.com/lechenh/KKT-Driving}.
\end{abstract}

\section{Introduction}

End-to-end autonomous driving has demonstrated strong
decision-making capabilities in complex traffic scenarios
by integrating perception, scene understanding, and
trajectory planning
\citep{codevilla2018cil,chitta2023transfuser,hu2023uniad,
jiang2023vad,jia2025drivetransformer}.
Despite substantial advances in planning architectures
\citep{liao2025diffusiondrive,Li2025LAW,Wang2026DriveJEPA,
sun2026sparsedrivev2}, imitation learning remains a
predominant training paradigm. Driving, however, is inherently
a multi-objective decision-making problem involving safety,
progress, and comfort, which conventional imitation learning
implicitly entangles within expert trajectories. Predictions
with similar imitation errors may exhibit substantially
different safety risks, while expert trajectories may not
fully exploit the progress permitted by safety constraints
\citep{bansal2019chauffeurnet,dauner2024navsim,
Wang2026BeyondDrive,rao2026drivesta}.
This raises a fundamental question:
\textit{Should driving objectives with distinct physical
properties be learned through the same form of supervision?}

From a constrained optimization perspective, safety defines the
feasible trajectory space, while progress is optimized within it
\citep{paden2016survey,schwarting2018planning}.
The Karush--Kuhn--Tucker (KKT) conditions characterize the
state-dependent activation of constraints and their gradients
\citep{boyd2004convex,nocedal2006numerical}.
This structure motivates two complementary learning forms:
explicit gradients for physical safety constraints and structured
matching to offline high-quality solutions for progress.
Imitation also captures residual safety knowledge and other
driving behaviors beyond the modeled constraints.

\begin{figure*}[t]
    \centering
    \includegraphics[width=0.90\textwidth]{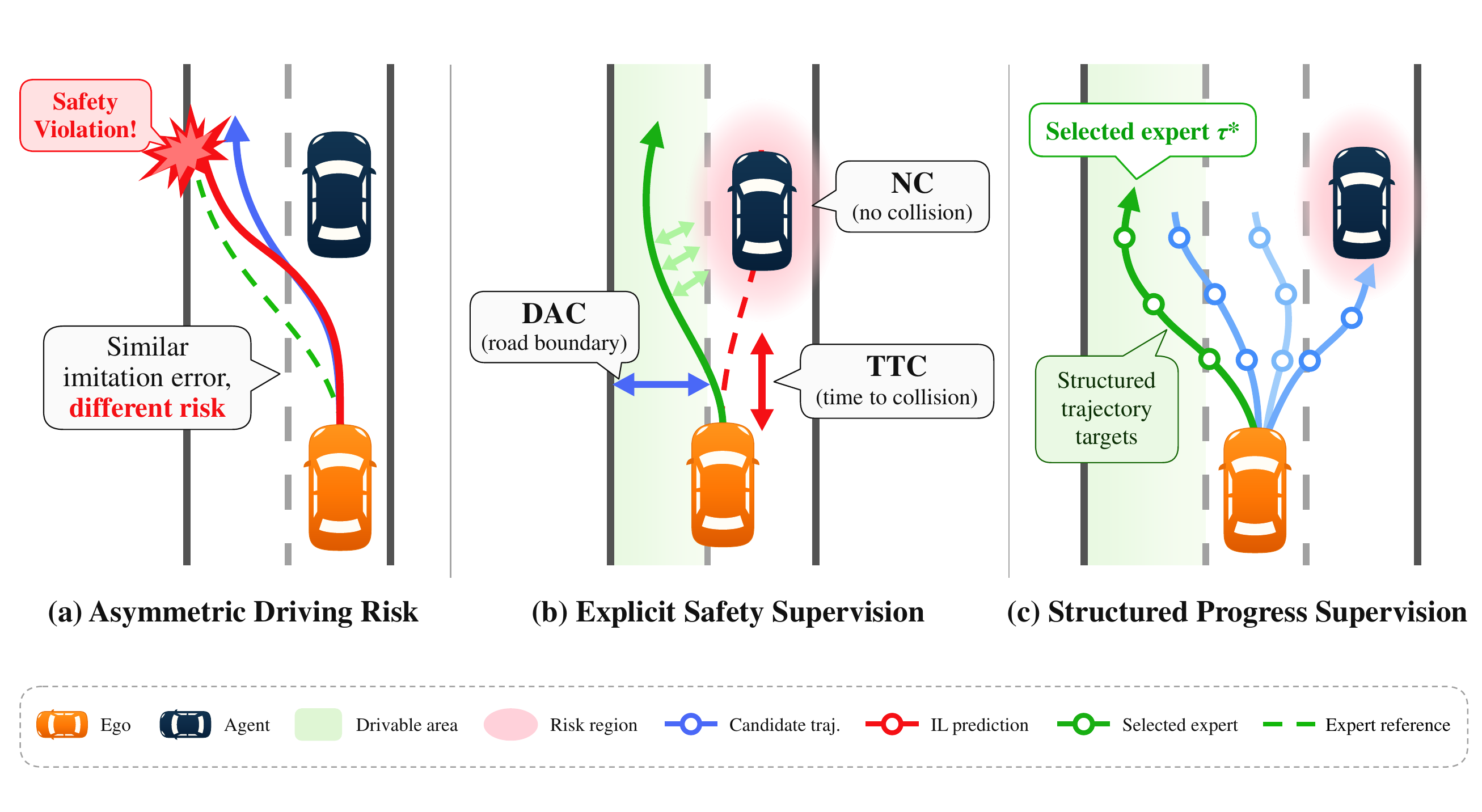}
    \caption{
    Overview of the proposed asymmetric supervision framework.
    The constrained optimization structure motivates
    state-dependent safety gradients and progress-oriented
    matching to near-optimal trajectory targets encoding coordinated
    safety--progress behaviors.
    }
    \label{fig:main}
\end{figure*}

As illustrated in Fig.~\ref{fig:main}, we establish three
principles for safety penalty gradients: boundary sensitivity,
far-field gradient decay, and bounded constraint activation.
They prescribe corrective signals near critical boundaries
while preserving optimization freedom in sufficiently safe
regions. Guided by these principles, we construct continuous
penalties for drivable area compliance (DAC), no at-fault
collision (NC), and time-to-collision (TTC) through functional
construction and physical parameter calibration.

For driving progress, offline high-quality trajectories encode
not only the desired progress but also how to achieve it while
respecting evaluated safety criteria. Unlike a terminal progress
objective, matching these trajectories supervises intermediate
poses. Building upon scored alternatives \citep{rao2026drivesta},
we select compatible targets within a near-optimal quality set.
Explicit safety gradients address constraint-sensitive errors
that remain under finite imitation accuracy.
Our framework achieves 92.3 PDMS on NAVSIM
\citep{dauner2024navsim} without additional parameters or
inference overhead.

Our main contributions are summarized as follows:

\begin{itemize}
    \item \textbf{Gradient-oriented characterization and
    construction of safety penalties.}
    We establish mathematical design principles for safety
    penalty gradients in end-to-end driving, characterizing
    boundary sensitivity, far-field gradient decay, and
    bounded constraint activation. Guided by these principles,
    we derive continuous, physically grounded safety penalties
    with state-dependent optimization behavior, providing
    foundational safety supervision complementary to imitation
    learning.

    \item \textbf{Progress-oriented structured supervision.}
    We transfer coordinated driving behaviors through structured
    matching and derive a safety-gated progress error bound.
    We select near-optimal targets balancing driving quality and
    initial supervision compatibility, and demonstrate their
    positive interaction with explicit safety supervision.

    \item \textbf{Performance and efficiency.}
    By reformulating learning objectives and supervision
    signals, our lightweight single-view direct planner
    achieves 92.3 PDMS on NAVSIM, the highest among compared
    single-view direct planners, without additional network
    parameters or inference overhead.
\end{itemize}
\section{Related Work}

\paragraph{End-to-End Driving Planning.}
End-to-end autonomous driving integrates perception, scene
understanding, and planning into a unified learning framework.
Early approaches established imitation learning as a practical
paradigm for driving policy learning
\citep{codevilla2018cil,bansal2019chauffeurnet,chen2019learning}.
Subsequent studies improved planning through Transformer-based
sensor fusion, planning-oriented architectures, and structured
scene representations
\citep{chitta2023transfuser,hu2023uniad,jiang2023vad,
weng2024paradrive,jia2025drivetransformer}.
Recent advances further incorporate latent world modeling
\citep{Li2025LAW,Zheng2025World4Drive,Zhang2025SeerDrive,
Wang2026DriveJEPA,Xia2026DriveLaW},
generative trajectory modeling
\citep{liao2025diffusiondrive,xing2025goalflow,wang2026meanfuser},
and proposal scoring
\citep{li2024hydramdp,jiang2026vadv2,sun2026sparsedrivev2}.
Complementary to these architectural advances, we focus on
reformulating driving supervision to improve direct planning
without increasing model complexity or inference cost.

\paragraph{Safety Constraints and Driving Objectives.}
Classical motion planning formulates driving as an optimization
problem involving safety constraints and performance objectives
\citep{werling2010frenet,paden2016survey,schwarting2018planning}.
Control barrier functions and differentiable distance representations
provide mathematical tools for safety-critical control and
collision avoidance
\citep{ames2017cbf,guthrie2022sdf}.
Learning-based planners incorporate explicit driving costs,
geometric constraints, and differentiable optimization
\citep{zeng2019inmp,bansal2019chauffeurnet,jiang2023vad,
huang2024dipp}.
Meanwhile, multi-objective learning studies address the interaction
and balancing of competing optimization objectives
\citep{sener2018multi,chen2018gradnorm,yu2020pcgrad,
liu2021cagrad,navon2022nashmtl}.
Drawing on constrained optimization
\citep{boyd2004convex,nocedal2006numerical},
we exploit the distinct physical roles of safety and progress
to construct continuous safety penalties with boundary-sensitive
gradients and far-field decay.

\paragraph{Expert Supervision and Trajectory Quality.}
The effectiveness of imitation learning depends on the quality
and distribution of expert demonstrations
\citep{ross2011dagger,bansal2019chauffeurnet,chen2019learning}.
Recent driving benchmarks enable trajectory evaluation beyond
geometric imitation accuracy by incorporating physical driving
criteria
\citep{dauner2023parting,dauner2024navsim,cao2025pseudo}.
Recent studies further explore alternatives to human demonstrations,
including hard-negative supervision, scored trajectory alternatives,
and reinforcement learning
\citep{zou2025diffusiondrivev2,Wang2026BeyondDrive,rao2026drivesta,
he2026drivezero,li2026recogdrive}.
Building upon scored trajectory alternatives
\citep{rao2026drivesta},
we investigate the trade-off between expert quality and supervision
discrepancy. Rather than exclusively pursuing the highest-scoring
trajectory, we select the closest expert to the initial planner
within a near-optimal trajectory set, enabling progress-aware
supervision alongside explicit safety optimization.


\section{Method}
\label{sec:method}


\subsection{Problem Formulation}
\label{sec:problem}

Given visual observations $\mathcal I$ and ego states
$\mathcal S$, an end-to-end driving planner predicts a future
trajectory
\begin{equation}
    \hat{\tau}=f_\theta(\mathcal X),
    \qquad
    \mathcal X=(\mathcal I,\mathcal S),
\end{equation}
where $\hat{\tau}\in\mathbb R^{T\times d}$ consists of
$T$ future ego states. Conventional imitation learning
optimizes
\begin{equation}
    \min_\theta
    \mathbb E_{(\mathcal X,\tau^E)\sim\mathcal D}
    \left[
        \mathcal L_k(f_\theta(\mathcal X),\tau^E)
    \right],
    \label{eq:imitation}
\end{equation}
where $\tau^E$ denotes the expert trajectory and
$\mathcal L_k$ is the trajectory-length-weighted
$\ell_1$ imitation loss.

Expert trajectories encode safety, progress, and other
driving objectives through a common geometric representation.
However, these objectives exhibit different responses to
trajectory deviations. We formulate their relationship
through constrained optimization and develop an asymmetric
supervision framework, as illustrated in
Fig.~\ref{fig:main}.


\subsection{KKT-Inspired Motivation for Asymmetric Supervision}
\label{sec:foundation}

\paragraph{Safety and progress in constrained optimization.}
For a driving scene $x$, the relationship between safety
and progress can be formulated as
\begin{equation}
    \begin{aligned}
        \max_{\tau}\quad & P_x(\tau)\\
        \mathrm{s.t.}\quad &
        g_i(\tau;x)\leq 0,\quad i=1,\ldots,M,
    \end{aligned}
    \label{eq:driving_optimization}
\end{equation}
where $P_x$ denotes ungated route-projection progress after
simulation, and $g_i$ represents
the $i$-th safety constraint. The feasible trajectory
space is
$\mathcal F_x=\{\tau:g_i(\tau;x)\leq0,\ \forall i\}$.

The associated Lagrangian is
\begin{equation}
    \mathscr L(\tau,\lambda)
    =
    -P_x(\tau)+
    \sum_{i=1}^{M}\lambda_i g_i(\tau;x).
\end{equation}
Under differentiability and appropriate constraint
qualifications, a local optimum $\tau^*$ satisfies
the Karush--Kuhn--Tucker (KKT) conditions
\citep{boyd2004convex,nocedal2006numerical}:
\begin{equation}
    \begin{aligned}
        \nabla_\tau P_x(\tau^*)
        &=
        \sum_{i=1}^{M}
        \lambda_i^*\nabla_\tau g_i(\tau^*;x),\\
        \lambda_i^*g_i(\tau^*;x)&=0,
        \qquad \lambda_i^*\geq0.
    \end{aligned}
    \label{eq:kkt}
\end{equation}

Complementary slackness deactivates strictly inactive constraints;
stationarity balances progress and weighted constraint gradients.
This motivates preserving state-dependent safety gradients while
learning progress from offline solutions that coordinate both roles.
For a differentiable penalty
$\mathcal E_i(\tau;x)=\phi_i(g_i(\tau;x))$, we have
\begin{equation}
    \nabla_\tau\mathcal E_i
    =
    \underbrace{\phi_i'(g_i)}_{\text{Activation}}
    \underbrace{\nabla_\tau g_i}_{\text{Direction}}.
    \label{eq:gradient_decomposition}
\end{equation}
The activation term characterizes the influence assigned
to a constraint by the chosen penalty, providing a
designable mechanism for shaping its contribution to
trajectory optimization.

\paragraph{Residual safety supervision.}
Driving safety encompasses both explicit physical
regularities and implicit knowledge of complex traffic
interactions. We express this distinction through a
conceptual decomposition of the underlying safety risk:
\begin{equation}
    \mathcal R_s^*(\tau;x)
    =
    \underbrace{\mathcal R_{\mathrm{phys}}(\tau;x)}
    _{\text{Physical component}}
    +
    \underbrace{\mathcal R_{\mathrm{res}}(\tau;x)}
    _{\text{Residual component}}.
    \label{eq:residual_safety}
\end{equation}
Conventional imitation learning relies on expert
trajectories to acquire both components implicitly.
We instead provide explicit supervision for physical
regularities, including road geometry, spatial separation,
and relative motion. Imitation learning complements
this foundational supervision with residual safety
knowledge while capturing progress and other driving
behaviors.

\paragraph{Boundary sensitivity of safety.}
Consider a binary safety condition
\begin{equation}
    B_i(\tau;x)
    =
    \mathbb I[g_i(\tau;x)\leq0].
\end{equation}
At a safety boundary accessible from both sides,
for any $\epsilon>0$, there exist trajectories
$\tau^+$ and $\tau^-$ such that
\begin{equation}
    \begin{aligned}
        \|\tau^+-\tau^-\|_1&<\epsilon,\\
        |B_i(\tau^+;x)-B_i(\tau^-;x)|&=1.
    \end{aligned}
    \label{eq:safety_discontinuity}
\end{equation}
Thus, arbitrarily small trajectory deviations can correspond
to finite changes in safety evaluation. Trajectory
regression alone cannot uniformly capture such changes
near constraint boundaries. Explicit safety penalties
provide corrective gradients associated with the underlying
physical constraints.

\paragraph{Progress-oriented structured matching.}
A terminal progress proxy $\widetilde P_x(z_T)$, with fixed
initial pose and reference, yields a scalar loss $\mathcal L_P$
as used in our scalar-progress exploration, whose direct derivatives
at differentiable points satisfy
\begin{equation*}
    \frac{\partial\mathcal L_P}{\partial z_t}=0,
    \qquad t<T,
\end{equation*}
where $z_t$ is the $t$-th predicted pose. Other losses and shared
parameters can still affect intermediate poses. Instead, an offline
high-quality trajectory specifies the intermediate behaviors
that realize progress under evaluated safety criteria. Exact
matching inherits the expert's behavior; for an ideal feasible
expert, let $P_x^*=\sup_{\tau\in\mathcal F_x}P_x(\tau)$ be finite
and $\varepsilon_P=P_x^*-P_x(\tau^E)$. Define the one-sided
progress discrepancy $\Delta P_x^-=[P_x(\tau^E)-P_x(\hat\tau)]_+$,
where $[a]_+=\max(a,0)$.
Then
\begin{equation}
    P_x^*-P_x(\hat\tau)\leq\varepsilon_P+\Delta P_x^-.
    \label{eq:progress_bound}
\end{equation}
Locally, if $\Delta P_x^-\leq K_{P,x}\|\hat\tau-\tau^E\|_1$,
matching controls the progress discrepancy. This contrasts with
boundary-sensitive safety outcomes (Eq.~\eqref{eq:safety_discontinuity}).
We therefore transfer complete trajectory solutions and retain
explicit safety corrections at the current prediction.
Appendix~\ref{app:progress_matching} analyzes the proxy and
local regularity of scored route progress.


\subsection{Gradient-Oriented Construction of Safety Penalties}
\label{sec:safety_construction}

\paragraph{Gradient characterization.}
Following Eq.~\eqref{eq:gradient_decomposition}, we
characterize safety penalties by their constraint
activation functions. Let $d_i(\tau;x)$ be a physical
safety margin, with larger values indicating safer
states, and let $m_i$ be the desired margin. Define
\begin{equation}
    z_i(\tau;x)=m_i-d_i(\tau;x),
    \qquad
    a_i(z_i)=\phi_i'(z_i),
    \label{eq:activation}
\end{equation}
where $z_i>0$ indicates a violation of the desired
margin. Motivated by the first-order decomposition and
the physical characteristics of driving constraints,
we formulate three task-driven design principles for
$a_i$.

\textit{(i) Boundary sensitivity.}
Safety-critical deviations require effective corrective
gradients and sensitivity to changes in risk near the
activation boundary:
\begin{equation}
    a_i(0)\geq c_i>0,
    \qquad
    a_i'(0)\geq\kappa_i>0.
    \label{eq:boundary_sensitivity}
\end{equation}

\textit{(ii) Far-field gradient decay.}
Constraints with sufficient safety margins should
exert diminishing influence on trajectory optimization:
\begin{equation}
    \lim_{z_i\to-\infty}a_i(z_i)=0.
    \label{eq:far_field}
\end{equation}
This property suppresses the influence of constraints
as trajectories move deeper into sufficiently safe regions,
allowing other supervision signals to shape driving behavior.

\textit{(iii) Bounded constraint activation.}
The corrective strength should increase with risk
while remaining bounded:
\begin{equation}
    0\leq a_i(z_i)\leq A_i,
    \qquad
    a_i'(z_i)\geq0,
    \label{eq:bounded_activation}
\end{equation}
where $A_i$ controls the maximum activation strength.

\paragraph{Functional construction.}
We start from the positive-part penalty, expressed
through a bounded activation variable:
\begin{equation}
    [z]_+
    =
    \max_{q\in[0,1]}qz.
    \label{eq:hinge}
\end{equation}
Its activation changes discontinuously at $z=0$.
To obtain a smooth transition, we introduce binary
entropy regularization:
\begin{equation}
    \phi_\beta(z)
    =
    \max_{q\in[0,1]}
    \left\{
        qz+\beta H(q)
    \right\},
    \label{eq:entropy_smoothing}
\end{equation}
where $\beta>0$ and
$H(q)=-q\log q-(1-q)\log(1-q)$.

The objective is strictly concave in $q$. Solving
its first-order condition gives
\begin{equation}
    \begin{aligned}
        z+\beta\log\frac{1-q^*}{q^*}&=0,\\
        q^*(z)&=\sigma(z/\beta),
    \end{aligned}
    \label{eq:activation_solution}
\end{equation}
where $\sigma$ denotes the sigmoid function.

Scaling the activation by $A$ and imposing
$\lim_{z\to-\infty}\phi(z)=0$ yield
\begin{equation}
    \begin{aligned}
        \phi(z;A,\beta)
        &=
        A\int_{-\infty}^{z}
        \sigma(u/\beta)\,\mathrm du\\
        &=
        A\beta\log(1+\exp(z/\beta)).
    \end{aligned}
    \label{eq:softplus_penalty}
\end{equation}
The resulting Softplus penalty satisfies
\begin{equation}
    \begin{aligned}
        a(z)&=A\sigma(z/\beta),\\
        a'(z)&=
        \frac{A}{\beta}
        \sigma(z/\beta)[1-\sigma(z/\beta)].
    \end{aligned}
    \label{eq:softplus_derivatives}
\end{equation}
In particular,
\begin{equation}
    \begin{aligned}
        a(0)&=\frac{A}{2},
        \qquad
        a'(0)=\frac{A}{4\beta},\\
        0<a(z)&<A,\\
        a(z)&\leq A\exp(z/\beta),
        \qquad z\leq0.
    \end{aligned}
    \label{eq:activation_properties}
\end{equation}
These expressions recover the desired properties
in Eqs.~\eqref{eq:boundary_sensitivity}--%
\eqref{eq:bounded_activation}, provided that
$A/2\geq c$ and $A/(4\beta)\geq\kappa$.

For an individual margin penalty, the corresponding
trajectory-space gradient is
\begin{equation}
    \nabla_\tau\phi_i(z_i)
    =
    A_i\sigma(z_i/\beta_i)\nabla_\tau z_i.
    \label{eq:physical_gradient}
\end{equation}
Whenever $\|\nabla_\tau z_i\|\leq G_i$,
its magnitude is bounded by $A_iG_i$.

\paragraph{Parameter calibration.}
With $z=m-d$ in Eq.~\eqref{eq:softplus_penalty},
$m$ determines the activation boundary, $A$ controls
maximum margin-gradient magnitude, and $\beta$ determines
the transition scale.

Let $\eta\in(0,1/2)$ denote the normalized activation
at a safety margin $d=m+\Delta$, where $\Delta>0$.
By Eq.~\eqref{eq:softplus_derivatives},
\begin{equation}
    \eta
    =
    \frac{1}{1+\exp(\Delta/\beta)}
    \quad\Longrightarrow\quad
    \beta
    =
    \frac{\Delta}{\log((1-\eta)/\eta)}.
    \label{eq:scale_calibration}
\end{equation}
This relates the transition scale to the distance over which
safety gradients remain effective.

We apply these design principles to the physical
constraints underlying DAC, NC, and TTC.
The implemented scalar penalties use
$A_i=1/\beta_i$.

To aggregate individual risk values, we employ
a soft risk aggregation operator
\begin{equation}
    \mathcal A(\mathbf v)
    =
    \sum_j v_j
    \frac{\exp(v_j/\gamma)}
    {\sum_k\exp(v_k/\gamma)},
    \label{eq:risk_aggregation}
\end{equation}
where $\gamma$ is the aggregation temperature.
The operator assigns greater weights to larger risk values.

\paragraph{Drivable area compliance (DAC).}
Let $\Omega_x$ denote the drivable region and
$\mathcal B_t(\tau)$ the ego footprint at time $t$.
Road compliance requires
$\mathcal B_t(\tau)\subseteq\Omega_x$.
We sample a set of points
$\{\mathbf q_{t,k}\}_k$ on and within the ego footprint
and compute their signed distances to the drivable
region:
\begin{equation}
    d_{t,k}^{\mathrm{DAC}}
    =
    D_{\Omega_x}(\mathbf q_{t,k}),
    \label{eq:dac_margin}
\end{equation}
where $D_{\Omega_x}$ is positive inside the drivable
region and negative outside.

Applying the continuous penalty to individual
margin deficits gives
\begin{equation}
    \mathcal E_{\mathrm{DAC}}
    =
    \mathcal A_t
    \left[
        \mathcal A_k
        \left[
            \phi_{\mathrm{DAC}}
            \left(
                m_{\mathrm{DAC}}
                -d_{t,k}^{\mathrm{DAC}}
            \right)
        \right]
    \right],
    \label{eq:dac_loss}
\end{equation}
where $\mathcal A_k$ and $\mathcal A_t$ denote
soft aggregation over footprint points and time steps,
respectively.
The signed-distance penalty provides corrective supervision
toward the drivable region.

\paragraph{Collision avoidance (NC).}
Let $\mathcal O_{j,t}$ denote the occupied region
of traffic participant $j$ at time $t$.
We represent the ego vehicle and traffic participants
using oriented bounding boxes and compute their
signed separation margin:
\begin{equation}
    d_{t,j}^{\mathrm{NC}}
    =
    \max_{\mathbf a\in\mathcal U_{t,j}}
    g_{t,j}^{(\mathbf a)},
    \label{eq:nc_margin}
\end{equation}
where $\mathcal U_{t,j}$ contains the four separating
axes of the two bounding boxes and
$g_{t,j}^{(\mathbf a)}$ denotes their signed gap
along axis $\mathbf a$.
Positive margins indicate separation, while negative
margins indicate overlap along all separating axes.

To account for the directional relevance of surrounding
traffic participants, we introduce
\begin{equation}
    w_{t,j}^{\mathrm{dir}}
    =
    \sigma\left(
        \frac{x_{t,j}^{\parallel}+\mu_{\mathrm{dir}}}
        {\beta_{\mathrm{dir}}}
    \right),
    \label{eq:directional_weight}
\end{equation}
where $x_{t,j}^{\parallel}$ denotes the relative
longitudinal position along the ego heading.

The collision penalty is constructed as
\begin{equation}
    \mathcal E_{\mathrm{NC}}
    =
    \mathcal A_{t,j}
    \left[
        w_{t,j}^{\mathrm{dir}}
        \phi_{\mathrm{NC}}
        \left(
            m_{\mathrm{NC}}-d_{t,j}^{\mathrm{NC}}
        \right)
    \right],
    \label{eq:nc_loss}
\end{equation}
where $\mathcal A_{t,j}$ jointly aggregates risks
across traffic participants and time steps. The margin-dependent
activation concentrates supervision on close interactions.


\paragraph{Time-to-collision (TTC).}
Spatial separation and relative motion jointly determine
collision risk. Let $c_{t,j}\geq0$ denote the
line-of-sight closing speed between the ego vehicle
and traffic participant $j$.
Considering reaction time $t_r$ and effective
deceleration $a_b>0$, the required braking distance is
\begin{equation}
    D_{\mathrm{brake}}(c_{t,j})
    =
    t_r c_{t,j}
    +\frac{c_{t,j}^{2}}{2a_b}.
    \label{eq:braking_distance}
\end{equation}
Using the spatial separation margin from
Eq.~\eqref{eq:nc_margin}, we define
\begin{equation}
    d_{t,j}^{\mathrm{brake}}
    =
    d_{t,j}^{\mathrm{NC}}
    -
    D_{\mathrm{brake}}(c_{t,j}).
    \label{eq:braking_margin}
\end{equation}

The braking risk is constructed as
\begin{equation}
    \begin{aligned}
        r_{t,j}^{\mathrm{brake}}
        &=
        w_{t,j}^{\mathrm{dir}}
        (1-\exp(-c_{t,j}))\\
        &\quad\cdot
        \phi_{\mathrm{brake}}
        \left(-d_{t,j}^{\mathrm{brake}}\right).
    \end{aligned}
    \label{eq:braking_risk}
\end{equation}
We further incorporate projected spatial conflicts
through short-horizon motion extrapolation.
Let $d_{t,j}^{\mathrm{proj}}(h)$ denote the
separation margin after projection interval $h$,
and let $\mathcal H$ be the set of projection intervals.
We define the minimum projected margin and its
associated risk activation as
\begin{equation}
    \begin{aligned}
        \bar d_{t,j}^{\mathrm{proj}}
        &=
        \min_{h\in\mathcal H}
        d_{t,j}^{\mathrm{proj}}(h),\\
        w_{t,j}^{\mathrm{proj}}
        &=
        \sigma\left(
            \frac{
                m_{\mathrm{proj}}
                -\bar d_{t,j}^{\mathrm{proj}}
            }{\beta_{\mathrm{proj}}}
        \right).
    \end{aligned}
    \label{eq:projected_risk}
\end{equation}
The resulting TTC penalty integrates braking risk
and projected spatial conflicts through
\begin{equation}
    \mathcal E_{\mathrm{TTC}}
    =
    \mathcal A_{t,j}
    \left[
        r_{t,j}^{\mathrm{brake}}
        w_{t,j}^{\mathrm{proj}}
    \right].
    \label{eq:ttc_loss}
\end{equation}

The projected risk activation concentrates braking supervision
on interactions with potential spatial conflicts.
The complete trajectory gradients include derivatives of
the physical risk variables, weighting functions, and
aggregation. Detailed geometric computations, validity
masks, and penalty parameters are provided in the appendix.


\subsection{Near-Optimal Expert Selection}
\label{sec:expert_selection}

We select high-quality targets using initial imitation discrepancy
as a compatibility criterion, motivated by Eq.~\eqref{eq:progress_bound}.
For scene $x$, let $\mathcal C(x)$ denote scored candidates
\citep{rao2026drivesta}, $S_x(\tau)$ their PDMS on $[0,100]$,
and $S_{\max}(x)=\max_{\tau\in\mathcal C(x)}S_x(\tau)$.
We define the near-optimal set
\begin{equation}
    \mathcal C_\delta(x)=\{\tau\in\mathcal C(x):S_x(\tau)\geq s_\delta(x)\},
    \label{eq:near_optimal_set}
\end{equation}
where $s_\delta(x)=\max(S_{\min},S_{\max}(x)-\delta)$ and
$\delta\geq0$. For a nonempty set, we select
\begin{equation}
    \tau_\delta^*\in
    \arg\min_{\tau\in\mathcal C_\delta(x)}\|\tau-\tau_0\|_1,
    \label{eq:expert_selection}
\end{equation}
where $\tau_0=f_{\theta_0}(\mathcal X)$ is the fixed initial
prediction. The highest-score expert $\tau_{\max}$ is admissible,
so the selected target satisfies
\begin{equation}
    \begin{aligned}
        S_{\max}(x)-S_x(\tau_\delta^*)&\leq\delta,\\
        \|\tau_\delta^*-\tau_0\|_1&\leq\|\tau_{\max}-\tau_0\|_1.
    \end{aligned}
    \label{eq:expert_properties}
\end{equation}
Let $s_x=S_x/100$, $p_x=\mathrm{EP}_x\in[0,1]$, and
$m_x=\mathrm{NC}_x\mathrm{DAC}_x$. Standard PDMS aggregation implies
$1-p_x\leq(12/5)(1-s_x)$; thus eligible experts have EP at least
97.6\% at $S_{\min}=99$. For a fixed PDM reference with gated progress $r_x$, let
$L_x=1/r_x$ if $r_x>5\,\mathrm{m}$ and $L_x=0$ otherwise.
For $\tau^E=\tau_\delta^*$, the official scoring structure gives
\begin{equation}
    \begin{aligned}
    1-p_x(\hat\tau)\leq &\ 1-m_x(\hat\tau)\\
    &+m_x(\hat\tau)\big[\tfrac{12}{5}(1-s_x(\tau^E))
       +L_x\Delta P_x^-\big].
    \end{aligned}
    \label{eq:score_matching_bound}
\end{equation}
The bound separates safety gating, expert quality and ungated
route progress discrepancy without assuming EP continuity.
When $m_x(\hat\tau)=1$, only expert quality and progress
discrepancy remain; when $m_x(\hat\tau)=0$, the bound reduces
to one. This captures why learning a high-quality target alone
need not preserve evaluated safety under finite matching error.
For the local condition following Eq.~\eqref{eq:progress_bound},
we may replace $\Delta P_x^-$ by $K_{P,x}\|\hat\tau-\tau^E\|_1$.
Typical perturbation responses support local regularity; occasional
projection switches are quantified in the appendix.
The initial distance in
Eq.~\eqref{eq:expert_selection} selects compatible targets, while
physical safety gradients address residual risks. The proof and
local regularity audit are in Appendix~\ref{app:progress_matching}.


\subsection{Joint Learning Objective}
\label{sec:joint_objective}

To transfer coordinated driving behaviors while correcting
constraint-sensitive prediction errors, we optimize
\begin{equation}
    \begin{aligned}
        \mathcal L_{\mathrm{total}}
        &=
        \mathcal L_k(\hat{\tau},\bar{\tau}^{E})
        +\mathcal E_s(\hat{\tau};x),\\
        \mathcal E_s
        &=
        \sum_{i\in\{\mathrm{DAC},\mathrm{NC},\mathrm{TTC}\}}
        \alpha_i\mathcal E_i,
    \end{aligned}
    \label{eq:joint_loss}
\end{equation}
where $\bar{\tau}^{E}$ denotes the selected
supervision trajectory, given by the cached
near-optimal expert when available and the original
expert otherwise.
The coefficient $\alpha_i>0$ balances the
contribution of each physical safety penalty.

Training first combines original experts with safety penalties
and then uses the resulting planner to select near-optimal
experts for joint training. At inference, $f_\theta(\mathcal X)$
directly predicts a single trajectory with the original
architecture and inference computation.


\section{Experiments}
\label{sec:experiments}

\subsection{Experimental Setup}
\label{sec:experimental_setup}

\paragraph{Dataset and Evaluation.}
We conduct experiments on NAVSIM~\citep{dauner2024navsim},
using NavTrain for training and evaluating on the 12,146
scenes of NavTest under the standard PDMS protocol.

\paragraph{Implementation Details.}
We adopt front-view MEA~\citep{hu2026mea} with a frozen
visual backbone, following Section~\ref{sec:joint_objective}.
We set $S_{\min}=99$ and $\delta=0.25$ and evaluate the main
safety and penalty ablations at epoch 3.
Architecture and training details are provided in the appendix.


\begin{table*}[!t]
    \centering
    \caption{
        Comparison with representative end-to-end planning methods
        on NAVSIM NavTest.
        C and L denote camera and LiDAR inputs, respectively,
        with the number preceding C indicating the number of cameras.
        Scorer indicates explicit trajectory scoring for candidate
        selection during inference.
        Best and second-best results are marked in
        \textbf{bold} and \underline{underline}, respectively.
    }
    \label{tab:main_results}
    \small
    \setlength{\tabcolsep}{4.5pt}
    \renewcommand{\arraystretch}{1.12}
    \begin{tabular}{lllccccccc}
        \toprule
        Method
        & Venue
        & Input
        & Scorer
        & NC $\uparrow$
        & DAC $\uparrow$
        & TTC $\uparrow$
        & EP $\uparrow$
        & C $\uparrow$
        & PDMS $\uparrow$ \\
        \midrule

        \multicolumn{10}{l}{
            \textit{Multi-candidate Planning}
        } \\

        DiffusionDrive~\citep{liao2025diffusiondrive}
        & CVPR'25 & 3C+L & $\checkmark$
        & 98.2 & 96.2 & 94.7 & 82.2
        & \textbf{100.0} & 88.1 \\

        WoTE~\citep{Li2025WoTE}
        & ICCV'25 & 3C+L & $\checkmark$
        & 98.5 & 96.8 & 94.9 & 81.9
        & \underline{99.9} & 88.3 \\

        DiffusionDriveV2~\citep{zou2025diffusiondrivev2}
        & arXiv'25 & 3C+L & $\checkmark$
        & 98.3 & 97.9 & 94.8 & 87.5
        & \underline{99.9} & 91.2 \\

        SparseDriveV2~\citep{sun2026sparsedrivev2}
        & ECCV'26 & 3C & $\checkmark$
        & 98.5 & 98.4 & 95.0
        & \underline{88.6}
        & \underline{99.9}
        & \underline{92.0} \\

        \midrule

        \multicolumn{10}{l}{
            \textit{Direct Planning}
        } \\

        UniAD~\citep{hu2023uniad}
        & CVPR'23 & 6C & $\times$
        & 97.8 & 91.9 & 92.9 & 78.8
        & \textbf{100.0} & 83.4 \\

        TransFuser~\citep{chitta2023transfuser}
        & TPAMI'23 & 3C+L & $\times$
        & 97.7 & 92.8 & 92.8 & 79.2
        & \textbf{100.0} & 84.0 \\

        LAW~\citep{Li2025LAW}
        & ICLR'25 & 1C & $\times$
        & 96.4 & 95.4 & 88.7 & 81.7
        & \underline{99.9} & 84.6 \\

        Epona~\citep{Zhang2025Epona}
        & ICCV'25 & 1C & $\times$
        & 97.9 & 95.1 & 93.8 & 80.4
        & \underline{99.9} & 86.2 \\

        DriveVLA-W0 (Query)~\citep{li2026drivevlaw0}
        & ICLR'26 & 1C & $\times$
        & 98.7 & 96.2 & 95.5 & 82.2
        & \textbf{100.0} & 88.4 \\

        Drive-JEPA (Direct)~\citep{Wang2026DriveJEPA}
        & arXiv'26 & 1C & $\times$
        & 98.7 & 96.2 & 95.5 & 82.9
        & \textbf{100.0} & 89.0 \\

        DriveLaW~\citep{Xia2026DriveLaW}
        & CVPR'26 & 1C & $\times$
        & \underline{99.0} & 97.1
        & \textbf{96.7} & 81.3
        & \textbf{100.0} & 89.1 \\

        MEA~\citep{hu2026mea}
        & arXiv'26 & 1C & $\times$
        & \textbf{99.1} & 97.7 & 96.4 & 84.1
        & \textbf{100.0} & 90.4 \\

        \midrule

        Ours (Safety Only)
        & -- & 1C & $\times$
        & \textbf{99.1}
        & \textbf{98.7}
        & \underline{96.5}
        & 84.9
        & \textbf{100.0}
        & 91.4 \\

        \rowcolor{gray!10}
        \textbf{Ours}
        & -- & 1C & $\times$
        & 98.4
        & \underline{98.6}
        & 94.7
        & \textbf{89.1}
        & \underline{99.9}
        & \textbf{92.3} \\

        \bottomrule
    \end{tabular}
\end{table*}

\subsection{Main Results}
\label{sec:main_results}

Our method achieves 92.3 PDMS, the highest among the
compared single-view direct planners, improving upon MEA
by 1.8 points without changing the planning architecture
or inference procedure (Table~\ref{tab:main_results}).
Relative to Safety Only, the full method increases EP from
84.87 to 89.12 and mean route progress by 1.47 m;
NC and TTC decrease by 0.71 and 1.74 points, respectively,
DAC by 0.07, and zero-score scenes increase from 254 to 347.
EP improves with all three safety metrics non-decreasing
in 7,280 scenes (59.94\%). Appendix~\ref{app:joint_changes}
reports paired scene statistics, and Appendix~\ref{app:pareto}
shows the safety--progress frontiers of the weight sweep.


\subsection{Ablation Studies}
\label{sec:ablation_studies}

\begin{table}[!htbp]
    \centering
    \caption{
        Expert and safety supervision ablations under matched Stage II
        training configurations. Zero counts zero-PDMS scenes.
        Safety components are ablated with near-optimal experts.
    }
    \label{tab:safety_ablation}
    \small
    \setlength{\tabcolsep}{1.4pt}
    \renewcommand{\arraystretch}{1.10}
        \begin{tabular}{@{}ccccccccc@{}}
            \toprule

            \multicolumn{3}{c}{Safety Supervision}
            & \multicolumn{6}{c}{Planning Performance} \\

            \cmidrule(lr){1-3}
            \cmidrule(lr){4-9}

            DAC
            & NC
            & TTC
            & NC $\uparrow$
            & DAC $\uparrow$
            & TTC $\uparrow$
            & EP $\uparrow$
            & PDMS $\uparrow$
            & Zero $\downarrow$ \\

            \midrule

            \multicolumn{9}{l}{\textit{Human experts}} \\
            $\times$ & $\times$ & $\times$
            & \textbf{99.06} & 97.22 & \textbf{96.30} & 83.64 & 89.95 & 437 \\
            $\checkmark$ & $\checkmark$ & $\checkmark$
            & 99.04 & \textbf{98.86} & 96.14 & 84.71 & 91.26 & \textbf{244} \\
            \midrule
            \multicolumn{9}{l}{\textit{Near-optimal experts}} \\
            $\times$ & $\times$ & $\times$
            & 97.85 & 94.76 & 92.85 & 87.28
            & 88.48 & 873 \\

            $\times$ & $\checkmark$ & $\checkmark$
            & 98.42 & 96.44 & 94.28 & 88.89
            & 90.74 & 606 \\

            $\checkmark$ & $\times$ & $\checkmark$
            & 97.42 & 98.49 & 92.39 & \textbf{89.21}
            & 91.08 & 482 \\

            $\checkmark$ & $\checkmark$ & $\times$
            & 98.27 & 98.47 & 94.34 & 88.91
            & 91.88 & 382 \\

            \midrule

            \rowcolor{gray!10}
            $\checkmark$ & $\checkmark$ & $\checkmark$
            & 98.43
            & 98.62
            & 94.72
            & 89.12
            & \textbf{92.26}
            & 347 \\

            \bottomrule
        \end{tabular}
\end{table}

\paragraph{Interaction of Safety and Expert Supervision.}
Table~\ref{tab:safety_ablation} varies expert type and safety
supervision under matched Stage II training. Replacing human experts
with near-optimal targets raises route progress by 2.25 m without
safety supervision and by 1.51 m with it, while changing PDMS by
$-1.465$ and $+1.00$, respectively. Safety gains rise from 1.31
to 3.78 points, yielding a positive interaction of 2.47 (paired
log-cluster bootstrap 95\% CI [1.76, 3.24]). Zero-score transitions
account for 98.75\% of this net interaction: safety supervision
recovers 608 versus 260 zero-score scenes with near-optimal versus
human experts. With safety supervision, the respective zero-score
counts are 347 and 244. Each safety component contributes to the full
result (Appendix~\ref{app:factorial}). Earlier eight-epoch imitation
of highest-score experts likewise improves EP but degrades safety
(Appendix~\ref{app:extended_highscore_il}).

\begin{table}[t]
    \centering
    \small
    \setlength{\tabcolsep}{2.5pt}
    \renewcommand{\arraystretch}{1.08}
    \caption{Comparison of safety penalty designs. The localized
    gradient-boost activation is defined in the appendix.}
    \label{tab:penalty_design}
    \begin{tabular}{@{}l c r@{}}
        \toprule
        Penalty Design
        & \shortstack{Normalized Gradient\\$a(z)/A$}
        & PDMS $\uparrow$ \\
        \midrule
        Hinge
        & $\sigma(1)\mathbb{I}[u>0]$
        & 91.94 \\

        Squared Hinge
        & $\sigma(1)[u]_+$
        & 91.40 \\

        Exponential
        & $\frac{1}{2}\exp(u/2)$
        & 92.12 \\

        \shortstack[l]{Gradient\\Desaturation}
        & $\sigma(u)+\frac{1}{4}[u-1]_+^2$
        & 92.06 \\

        \shortstack[l]{Localized Gradient\\Boost}
        & $\sigma(u)+0.05\Delta H(u)$
        & 91.23 \\

        \midrule
        \textbf{Ours}
        & $\boldsymbol{\sigma(u)}$
        & \textbf{92.26} \\
        \bottomrule
    \end{tabular}
\end{table}

\paragraph{Effect of Penalty Gradient Design.}
We vary the DAC and NC outer penalties with fixed risk
geometry and aggregation. Softplus leads the comparison
(Table~\ref{tab:penalty_design}); desaturation increases
high-risk activation and the localized boost modifies the
low-risk profile (Appendix~\ref{app:alternative_penalties}).

\paragraph{Effect of Risk Aggregation.}
Compared with monotonic LogSumExp, our aggregation
achieves 92.2628 PDMS and 347 zero-score scenes, versus
91.4066 and 468. The PDMS gain is 0.8561 (paired
bootstrap 95\% CI [0.5674, 1.1934]), with gains in NC,
DAC, and TTC of 0.284, 0.749, and 0.782. Clipping negative
aggregation derivatives at fixed forward values yields an
opposing total safety gradient in 32 of 12,124 valid
NavTest scenes (0.26\%; Appendix~\ref{app:aggregation_diagnostic}).

\begin{table}[!htbp]
    \centering
    \small
    \setlength{\tabcolsep}{6pt}
    \caption{Comparison of expert selection strategies under identical training configurations.}
    \label{tab:expert_selection}
    \begin{tabular}{@{}lcc@{}}
        \toprule
        Expert Selection & PDMS $\uparrow$ & Zero $\downarrow$ \\
        \midrule
        Highest-score & 92.1650 & 364 \\
        Strict Matching ($\delta=0$) & 92.0517 & 382 \\
        Random Near-optimal & 90.7335 & 623 \\
        Near-optimal ($\delta=0.25$) & \textbf{92.2628} & \textbf{347} \\
        \bottomrule
    \end{tabular}
\end{table}

\paragraph{Effect of Near-Optimal Expert Selection.}
Compatibility-based selection improves PDMS over random
near-optimal sampling by 1.5293 (paired bootstrap 95\% CI
[1.0579, 2.0393]) and reduces zero-score scenes by 276
(Table~\ref{tab:expert_selection}). Relative to strict
matching, $\delta=0.25$ adds 0.2111 PDMS. The difference
from highest-score selection is 0.0978 (paired bootstrap
95\% CI [-0.0844, 0.2915]).

Earlier Stage I terminal progress supervision raised EP by 0.19
and 0.90 points at two tested weights, but reduced PDMS by 0.06
and 0.29, respectively (Appendix~\ref{app:scalar_progress_exploration}).
Across 98,795 NavTrain scenes with valid near-optimal sets,
compatibility-based selection reduces initial imitation
discrepancy by 20.16\% on average (scene-wise) at a mean
expert quality gap of 0.0802 PDMS points; mean expert EP
remains 99.795 (99.984 for highest-score experts), and 52.82\%
retain the highest score (Appendix~\ref{app:expert_compatibility}).


\subsection{Empirical Analysis of Safety Gradients}
\label{sec:gradient_analysis}

\begin{figure}[!t]
    \centering
    \includegraphics[
        width=\columnwidth
    ]{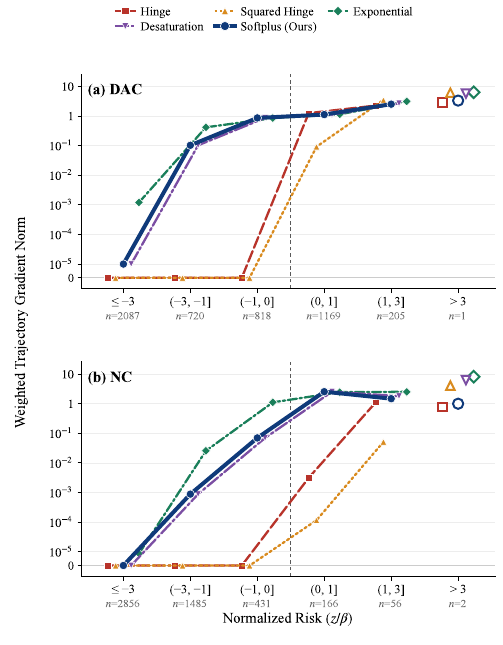}
    \caption{
        Median weighted trajectory gradient norms for DAC
        and NC across risk intervals on 5,000 NavTrain scenes.
        A symmetric logarithmic scale is used, with sparse
        tail observations displayed separately.
    }
    \label{fig:safety_gradients}
\end{figure}

Figure~\ref{fig:safety_gradients} shows near-zero gradients
in safe regions and stronger corrective signals near the
desired margin; high-risk gradients remain more moderate
than Exponential and Desaturation. On 4,995 valid NavTrain
scenes, weighted safety and imitation trajectory gradients
$g_s$ and $g_{\mathrm{IL}}$ have negative cosine similarity
in 56.82\%. Let $r=\|g_s\|_2/\|g_{\mathrm{IL}}\|_2$ and
$c=\cos(g_s,g_{\mathrm{IL}})$. The first-order safety loss
change along the joint negative trajectory gradient is
$-q\|g_s\|_2^2$ per unit step, where
\begin{equation}
 q=\frac{\langle g_s,g_s+g_{\mathrm{IL}}\rangle}{\|g_s\|_2^2}
 =1+\frac{c}{r}.
 \label{eq:joint_gradient}
\end{equation}
Using maximum normalized scene risk $u$, median $r$ is
$2.14\times10^{-4}$ for $u\leq-3$.
Near the boundary ($-1<u\leq0$), it rises to 3.75,
and 578 of 625 conflicting scenes still have $q>0$.
For $0<u\leq3$, 99.10\% of scenes have $q>0$.
Using the same Softplus loss as a reference, at $-1<u\leq0$
the joint direction increases that loss in 60.78\% of
scenes for both Hinge variants, versus 4.61\% for Softplus
(Appendix~\ref{app:joint_gradients}). The local trajectory
criterion is distinct from parameter updates: in the AdamW
replay, per-scene sign agreement is 52.20\%, and mean safety
loss decreases in 124 of 160 batches.

\subsection{Cross-Architecture Generalization}

On the three-camera Latent TransFuser (LTF), our framework improves PDMS by 3.4 points over IL fine-tuning (Table~\ref{tab:ltf_generalization}). As in MEA, Stage II increases EP (81.74 to 84.98) while trading off NC and TTC. Relative to IL fine-tuning, DAC and EP improve by 3.14 and 5.28 points, respectively, with 281 fewer zero-score scenes (Appendix~\ref{app:ltf_details}).

\begin{table}[!htbp]
    \centering
    \small
    \caption{Cross-architecture evaluation on Latent TransFuser.}
    \label{tab:ltf_generalization}
    \begin{tabular}{lc}
        \toprule
        Method & PDMS $\uparrow$ \\
        \midrule
        LTF (Official) & 84.1 \\
        LTF (Fine-tuning) & 84.8 \\
        LTF + Safety Supervision & 87.3 \\
        LTF + Full Framework & \textbf{88.2} \\
        \bottomrule
    \end{tabular}
\end{table}

\section{Conclusion}
\label{sec:conclusion}

We propose asymmetric driving supervision through gradient-oriented safety penalties and structured matching to near-optimal trajectories. Controlled experiments reveal a positive interaction between safety supervision and progress-oriented expert learning. Our framework achieves 92.3 PDMS on NAVSIM without additional inference computation and improves performance across two planning architectures.

\clearpage

\bibliography{refs}
\bibliographystyle{icml2027}

\clearpage
\appendix

\section{Implementation Details}
\label{app:implementation}

\subsection{Network Architecture}
\label{app:architecture}

The planning model adopts a single-front-view end-to-end
architecture that directly predicts future ego trajectories
from visual observations and ego states. Two consecutive
front-view images with a resolution of $256\times512$ are
processed by a pretrained ViT-L visual encoder. The projected
visual features form 128 visual tokens, which are combined
with an ego-state token and passed to the trajectory planner.

The planner consists of three Transformer encoder layers
and three Transformer decoder layers, with a hidden dimension
of 256, eight attention heads, and a feed-forward dimension
of 1024. Sigmoid-L1 normalization is applied to encoder
self-attention and decoder cross-attention.

The final decoder cross-attention layer additionally
incorporates second-order covariance aggregation. For each
attention head, a weighted covariance matrix is constructed
from the 32-dimensional value features. Its 528 upper-triangular
entries, including the diagonal, are mapped to a
32-dimensional feature and added to the corresponding
first-order attention output. Eight planning queries predict
future ego poses at intervals of 0.5 seconds, covering a
planning horizon of four seconds. Each pose consists of
two-dimensional position and heading.

\begin{table}[!t]
    \centering
    \caption{Network architecture configurations.}
    \label{tab:app_architecture}
    \small
    \setlength{\tabcolsep}{5pt}
    \renewcommand{\arraystretch}{1.08}
    \begin{tabular}{lc}
        \toprule
        Configuration & Value \\
        \midrule
        Input modality & Front-view camera \\
        Input frames & 2 \\
        Image resolution & $256\times512$ \\
        Visual backbone & ViT-L \\
        Visual tokens & 128 \\
        Ego-state tokens & 1 \\
        Planner encoder layers & 3 \\
        Planner decoder layers & 3 \\
        Hidden dimension & 256 \\
        Attention heads & 8 \\
        FFN dimension & 1024 \\
        Attention normalization & Sigmoid-L1 \\
        Covariance aggregation & Decoder layer 3 \\
        Planning queries & 8 \\
        Prediction interval & 0.5 s \\
        Planning horizon & 4 s \\
        Output dimensions per step & 3 \\
        \bottomrule
    \end{tabular}
\end{table}

Throughout both training stages, the visual encoder,
visual projection layer, and covariance mapping remain
frozen. Only the trajectory planner and its output head
are optimized.

As summarized in Table~\ref{tab:app_parameters}, the complete
inference model contains 310.12 million parameters, of which
5.83 million (1.88\%) are trainable. The proposed safety
supervision and expert selection operate during training,
preserving the original planning architecture, parameter
count, and inference procedure.

\begin{table}[!t]
    \centering
    \caption{Parameter composition of the planning model.}
    \label{tab:app_parameters}
    \small
    \setlength{\tabcolsep}{3.5pt}
    \renewcommand{\arraystretch}{1.10}
    \begin{tabular}{lrc}
        \toprule
        Module & Parameters & Trainable \\
        \midrule
        Visual encoder & 303,885,312 & $\times$ \\
        Visual projection & 262,400 & $\times$ \\
        Covariance mapping & 135,424 & $\times$ \\
        Planner and output head & 5,834,243 & $\checkmark$ \\
        \midrule
        Total & 310,117,379 & -- \\
        \bottomrule
    \end{tabular}
\end{table}

\subsection{Training Configuration}
\label{app:training}

Training consists of two stages. Stage I initializes the
planner from the original model and jointly optimizes
imitation learning with human expert trajectories and
continuous physical safety supervision. Stage II constructs
a fixed near-optimal expert cache using the Stage I planner
and further optimizes the joint learning objective.

Both stages use 100,928 NavTrain training scenes and an
internal validation set of 2,308 scenes. Visual features
are cached before planner optimization. The main Stage II
experiments and controlled ablations are conducted on a
single NVIDIA RTX 3090 GPU with 24 GB memory.

Stage I is trained for three epochs, with the checkpoint
from epoch 2 selected using internal validation. This
checkpoint achieves a NavTest PDMS of 91.3940 and is reused
as the initialization for Stage II. Stage II uses a five-epoch cosine schedule; the main
safety-component, penalty-design, and factorial runs are
trained for three epochs and evaluated at epoch 3 (seed
20261202).

\begin{table*}[!t]
    \centering
    \caption{Training configurations for the two learning stages.}
    \label{tab:app_training}
    \small
    \setlength{\tabcolsep}{12pt}
    \renewcommand{\arraystretch}{1.08}
    \begin{tabular}{lcc}
        \toprule
        Configuration & Stage I & Stage II \\
        \midrule
        Initial checkpoint PDMS & 90.4278 & 91.3940 \\
        Expert supervision & Human expert & Near-optimal expert \\
        Training scenes & 100,928 & 100,928 \\
        Validation scenes & 2,308 & 2,308 \\
        Optimizer & AdamW & AdamW \\
        Batch size & 32 & 32 \\
        Initial learning rate & $10^{-5}$ & $10^{-5}$ \\
        Minimum learning rate & $10^{-6}$ & $10^{-6}$ \\
        Learning rate schedule & Cosine & Cosine \\
        Weight decay & $10^{-4}$ & $10^{-4}$ \\
        Gradient clipping & 1.0 & 1.0 \\
        Training precision & FP32 & FP32 \\
        Training epochs (main runs) & 3 & 3 \\
        Stage II schedule horizon & -- & 5 epochs \\
        Reported checkpoint & Epoch 2 & Epoch 3 \\
        \midrule
        Imitation coefficient & 1.0 & 1.0 \\
        DAC coefficient & 0.2752087806 & 0.82562634 \\
        NC coefficient & 0.1626131668 & 0.60 \\
        TTC coefficient & 0.00093330525 & 0.0025 \\
        \midrule
        NavTest PDMS & 91.3940 & 92.2628 \\
        \bottomrule
    \end{tabular}
\end{table*}

The learning rate is annealed according to the number of
optimization steps. Detailed hyperparameters are provided
in Table~\ref{tab:app_training}.

The complete Stage II objective is
\begin{equation}
\begin{aligned}
    \mathcal L_{\mathrm{total}}
    ={}&
    \mathcal L_{\mathrm{IL}}
    +0.82562634\,\mathcal E_{\mathrm{DAC}}
    \\
    &+0.60\,\mathcal E_{\mathrm{NC}}
    +0.0025\,\mathcal E_{\mathrm{TTC}}.
\end{aligned}
\label{eq:app_training_objective}
\end{equation}

Driving progress is incorporated through near-optimal
expert supervision, without an additional explicit
progress term in the training objective.

\paragraph{Safety Coefficient Exploration in Stage I.}
Before introducing near-optimal expert supervision,
we conduct sequential coefficient searches for DAC,
NC, and different TTC formulations while retaining
the original human expert trajectories.
We first explore the DAC coefficient, subsequently
incorporate NC supervision, and finally compare
different TTC formulations and their coefficient scales.

As summarized in Table~\ref{tab:stage1_search},
the DAC-only configuration achieves its highest PDMS
at a scaling factor of 14.
After incorporating NC supervision, the combination
of DAC at a factor of 16 and NC at a factor of 8
achieves a PDMS of 91.3758.
Further incorporating TTC supervision yields a best
observed PDMS of 91.4043 with the extrapolation-based
formulation, while the adopted fusion-based formulation
achieves a comparable PDMS of 91.3940.

The latter configuration integrates braking risk
and projected spatial conflicts and serves as the
initialization for near-optimal expert selection
and subsequent joint learning in Stage II.

\begin{table}[!t]
    \centering
    \caption{
        Safety coefficient exploration under original
        human expert supervision in Stage I.
        Scaling factors are defined relative to the
        reference coefficient of each safety component
        or TTC formulation.
        The reported ranges indicate the minimum and
        maximum factors in the discrete searches.
    }
    \label{tab:stage1_search}
    \small
    \setlength{\tabcolsep}{2pt}
    \renewcommand{\arraystretch}{1.15}
        \begin{tabular}{@{}lccc@{}}
            \toprule
            Safety Component
            & \shortstack{Search\\Range}
            & \shortstack{Best\\Scale}
            & PDMS $\uparrow$ \\
            \midrule

            DAC (Only)
            & $\times 2$--$\times 32$
            & $\times 14$
            & 91.2831 \\

            NC (with DAC)
            & $\times 1$--$\times 8$
            & $\times 8$
            & 91.3758 \\

            Braking TTC
            & $\times 0.05$--$\times 32$
            & $\times 0.4$
            & 91.3853 \\

            Extrapolation TTC
            & $\times 0.05$--$\times 1024$
            & $\times 128$
            & \textbf{91.4043} \\

            \midrule

            Fusion TTC (Adopted)
            & $\times 1$--$\times 32$
            & $\times 1$
            & 91.3940 \\

            \bottomrule
        \end{tabular}
\end{table}


\subsection{Latent TransFuser Training}
\label{app:ltf_details}
Starting from the official three-camera LTF checkpoint, we
freeze the visual backbone and semantic head and retain the
relative detection and semantic auxiliary weights, scaling
the original objective by the inverse trajectory coefficient
($1/10$). Training uses AdamW with effective batch size 32
and seed 20261202. Both runs complete two epochs per stage;
internal validation selects epochs 1/1 for IL fine-tuning and
2/2 for the proposed framework. The IL run uses human targets throughout. For the proposed
framework, Stage I uses human targets and the safety coefficients in
Table~\ref{tab:app_training}. Stage II reselects near-optimal
experts using LTF's own Stage I predictions and uses the
Stage II safety coefficients. Table~\ref{tab:app_ltf_metrics}
reports the full NavTest results, including the intermediate
Stage I checkpoint.

\begin{table*}[!t]
    \centering
    \caption{Latent TransFuser performance on NavTest. C is Comfort.}
    \label{tab:app_ltf_metrics}
    \small
    \setlength{\tabcolsep}{7pt}
    \begin{tabular}{lrrrrrrr}
    \toprule
    Method & NC & DAC & TTC & EP & C & PDMS & Zero \\
    \midrule
Official & 97.79 & 92.79 & 93.31 & 78.94 & 99.98 & 84.15 & 1110 \\
IL fine-tuning & 97.84 & 93.30 & 93.36 & 79.70 & 99.98 & 84.78 & 1047 \\
Stage I (Safety) & 98.03 & 95.97 & 93.84 & 81.74 & 99.98 & 87.31 & 708 \\
Full framework & 97.05 & 96.44 & 92.52 & 84.98 & 99.98 & 88.21 & 766 \\
    \bottomrule
    \end{tabular}
\end{table*}

\subsection{Implementation of Safety Penalties}
\label{app:safety_implementation}

\paragraph{Imitation objective.}
Let $T=8$ denote the number of predicted future poses.
For the $b$-th scene in a training batch, the mean absolute
pose discrepancy between the prediction and its expert
trajectory is
\begin{equation}
    D_b
    =
    \frac{1}{3T}
    \sum_{t=1}^{T}
    \sum_{j\in\{x,y,\theta\}}
    \left|
    \hat{\tau}_{b,t,j}
    -
    \tau^E_{b,t,j}
    \right|.
    \label{eq:app_pose_discrepancy}
\end{equation}

The spatial length of the expert trajectory is computed
over its future waypoints:
\begin{equation}
    \ell_b
    =
    \sum_{t=1}^{T-1}
    \left\|
    p^E_{b,t+1}
    -
    p^E_{b,t}
    \right\|_2,
    \label{eq:app_trajectory_length}
\end{equation}
where $p^E_{b,t}$ denotes the two-dimensional position
of the expert at time step $t$.

The corresponding scene weight is
\begin{equation}
    w_b=\frac{1}{5+\ell_b}.
    \label{eq:app_imitation_weight}
\end{equation}

For a batch of size $B$, the imitation objective is
\begin{equation}
    \mathcal L_{\mathrm{IL}}
    =
    \frac{\sum_{b=1}^{B}w_bD_b}
         {\sum_{b=1}^{B}w_b}.
    \label{eq:app_weighted_imitation}
\end{equation}

The trajectory-length weighting adjusts the relative
contributions of scenes with different spatial motion
scales during batch optimization.

\paragraph{Temporal interpolation.}
The current ego pose is prepended to the eight predicted
future poses. The resulting four-second trajectory is
interpolated at 10 Hz, yielding 41 poses including the
current time step. Positions are linearly interpolated,
while headings are interpolated along the shortest angular
difference.

\paragraph{Risk aggregation.}
For a collection of local risk values
$\boldsymbol v=(v_1,\ldots,v_N)$, the soft risk aggregation
operator is defined as
\begin{equation}
    \mathcal A_\gamma(\boldsymbol v)
    =
    \sum_{j=1}^{N}p_jv_j,
    \qquad
    p_j
    =
    \frac{\exp(v_j/\gamma)}
         {\sum_{k=1}^{N}\exp(v_k/\gamma)}.
    \label{eq:app_risk_aggregation}
\end{equation}

The temperature is set to $\gamma=0.1$ for all safety
components. Larger local risks receive greater aggregation
weights, allowing the safety objective to emphasize critical
vehicle footprint points, time steps, and interacting agents.

Validity masks are applied to map queries and agent
trajectories. The resulting scene-level safety energies
are averaged across the training batch.

\paragraph{Drivable area compliance (DAC).}
For each interpolated ego pose, nine footprint points are
constructed, consisting of four corners, four edge
midpoints, and the vehicle center. The signed distance
$d_{t,k}^{\mathrm{DAC}}$ of footprint point $k$ at time
$t$ is obtained through bilinear sampling of the drivable
area signed distance field. Positive distances indicate
locations inside the drivable area.

The local road-compliance risk is
\begin{equation}
    v_{t,k}^{\mathrm{DAC}}
    =
    \operatorname{softplus}
    \left(
    \frac{0.5-d_{t,k}^{\mathrm{DAC}}}{0.35}
    \right).
    \label{eq:app_dac_local}
\end{equation}

Invalid map queries contribute zero local risk.
The complete DAC energy is computed by aggregating
over footprint points and subsequently over time:
\begin{equation}
    \mathcal E_{\mathrm{DAC}}
    =
    \mathcal A_t
    \left[
        \mathcal A_k
        \left[v_{t,k}^{\mathrm{DAC}}\right]
    \right].
    \label{eq:app_dac_energy}
\end{equation}

This footprint-based construction accounts for the spatial
extent of the ego vehicle when evaluating its relationship
with road boundaries.

\paragraph{No collision (NC).}
The spatial relationship between the ego vehicle and
each interacting agent is evaluated using the separating
axis representation of their oriented bounding boxes.

Let $\mathcal U_{t,j}$ denote the four separating axes
associated with the ego box and agent $j$ at time $t$.
For an axis $k$, let $g_{t,j,k}$ denote the signed gap
between the projected box intervals. The signed
separating-axis margin is
\begin{equation}
    d_{t,j}^{\mathrm{NC}}
    =
    \max_{k\in\mathcal U_{t,j}}
    g_{t,j,k}.
    \label{eq:app_nc_margin}
\end{equation}

A positive margin indicates separation along at least
one axis, while a negative margin indicates overlapping
projections along all four axes.

To account for the relative longitudinal position of
interacting agents, a directional weight is defined as
\begin{equation}
    w_{t,j}^{\mathrm{dir}}
    =
    \sigma
    \left(
    \frac{x_{t,j}^{\parallel}+0.75}{0.5}
    \right),
    \label{eq:app_directional_weight}
\end{equation}
where $x_{t,j}^{\parallel}$ denotes the longitudinal
position of agent $j$ relative to the ego vehicle.

The resulting local collision risk is
\begin{equation}
    v_{t,j}^{\mathrm{NC}}
    =
    w_{t,j}^{\mathrm{dir}}
    \operatorname{softplus}
    \left(
    \frac{0.5-d_{t,j}^{\mathrm{NC}}}{0.30}
    \right).
    \label{eq:app_nc_local}
\end{equation}

The NC energy jointly aggregates the local risks across
time steps and agents:
\begin{equation}
    \mathcal E_{\mathrm{NC}}
    =
    \mathcal A_{t,j}
    \left[
    v_{t,j}^{\mathrm{NC}}
    \right].
    \label{eq:app_nc_energy}
\end{equation}

Invalid agent trajectories and agents already overlapping
with the ego vehicle at the initial time step are masked
out of the NC supervision.

\paragraph{Time to collision (TTC).}
Dynamic safety supervision incorporates relative motion,
braking requirements, and potential spatial conflicts.

Let $c_{t,j}\geq0$ denote the nonnegative closing speed
along the line of sight between the ego vehicle and
agent $j$. The required braking distance is
\begin{equation}
    D_{\mathrm{brake}}(c_{t,j})
    =
    t_rc_{t,j}
    +
    \frac{c_{t,j}^{2}}{2a_b},
    \label{eq:app_braking_distance}
\end{equation}
where the reaction time is $t_r=0.5$ s and the braking
deceleration magnitude is $a_b=4.0$ m/s$^2$.

The braking margin is defined by
\begin{equation}
    d_{t,j}^{\mathrm{brake}}
    =
    d_{t,j}^{\mathrm{NC}}
    -
    D_{\mathrm{brake}}(c_{t,j}).
    \label{eq:app_braking_margin}
\end{equation}

The corresponding braking risk is
\begin{equation}
\begin{aligned}
    r_{t,j}^{\mathrm{brake}}
    ={}&
    w_{t,j}^{\mathrm{dir}}
    (1-e^{-c_{t,j}})
    \\
    &\cdot
    \operatorname{softplus}
    \left(
        -\frac{d_{t,j}^{\mathrm{brake}}}{0.5}
    \right).
\end{aligned}
\label{eq:app_braking_risk}
\end{equation}

To incorporate potential spatial conflicts, the ego
vehicle is extrapolated from each predicted pose using
its corresponding speed and heading. The projection
horizons are
\begin{equation}
    \mathcal H=\{0,0.3,0.6,0.9\}\ \mathrm{s}.
    \label{eq:app_projection_horizons}
\end{equation}

Let $g_{t,j}^{(h)}$ denote the signed spatial gap between
the extrapolated ego box and the corresponding agent
box at projection horizon $h$. The minimum projected
margin is
\begin{equation}
    d_{t,j}^{\mathrm{proj}}
    =
    \min_{h\in\mathcal H}g_{t,j}^{(h)}.
    \label{eq:app_projected_margin}
\end{equation}

A smooth spatial-conflict gate is then constructed as
\begin{equation}
    w_{t,j}^{\mathrm{proj}}
    =
    \sigma
    \left(
    \frac{0.10-d_{t,j}^{\mathrm{proj}}}{0.20}
    \right).
    \label{eq:app_projection_gate}
\end{equation}

The complete dynamic safety energy is
\begin{equation}
    \mathcal E_{\mathrm{TTC}}
    =
    \mathcal A_{t,j}
    \left[
    r_{t,j}^{\mathrm{brake}}
    w_{t,j}^{\mathrm{proj}}
    \right].
    \label{eq:app_ttc_energy}
\end{equation}

The fusion of braking risk and projected spatial conflict
incorporates both relative-motion severity and the geometric
relevance of the interaction. Gradients are propagated
through the braking risk, directional weight, and
spatial-conflict gate.

\begin{table}[!t]
    \centering
    \caption{Physical parameters of the safety penalties.}
    \label{tab:app_safety_parameters}
    \small
    \setlength{\tabcolsep}{4pt}
    \renewcommand{\arraystretch}{1.10}
    \begin{tabular}{lc}
        \toprule
        Parameter & Value \\
        \midrule
        Interpolation frequency & 10 Hz \\
        Risk aggregation temperature & 0.1 \\
        DAC footprint samples & 9 \\
        DAC desired margin & 0.5 m \\
        DAC penalty scale & 0.35 m \\
        NC desired margin & 0.5 m \\
        NC penalty scale & 0.30 m \\
        Directional offset & 0.75 m \\
        Directional scale & 0.5 m \\
        Reaction time & 0.5 s \\
        Braking deceleration & 4.0 m/s$^2$ \\
        Braking penalty scale & 0.5 m \\
        Projection horizons (s) & $0,0.3,0.6,0.9$ \\
        Projected clearance threshold & 0.10 m \\
        Projection gating scale & 0.20 m \\
        \bottomrule
    \end{tabular}
\end{table}

Table~\ref{tab:app_safety_parameters} summarizes the
physical parameters used in the safety objectives.

For the general penalty construction
\begin{equation}
    \phi(z;A,\beta)
    =
    A\beta\log(1+e^{z/\beta}),
    \label{eq:app_general_penalty}
\end{equation}
the implementation sets $A=1/\beta$, yielding the
normalized Softplus form
$\phi(z)=\operatorname{softplus}(z/\beta)$.

\subsection{Expert Selection Implementation}
\label{app:expert_implementation}

Near-optimal expert selection is performed offline before
Stage II training. For each training scene $x$, a scored
candidate trajectory set $\mathcal C(x)$ is used to
construct the near-optimal subset
\begin{equation}
\begin{aligned}
    \mathcal C_\delta(x)
    &=\big\{\tau\in\mathcal C(x):\\
    &\qquad S_x(\tau)\geq\max(99,S_{\max}(x)-0.25)\big\},
\end{aligned}
\label{eq:app_near_optimal_set}
\end{equation}
where candidate scores are expressed on the 100-point PDMS scale.
The DriveSTA pre-scored labels follow the reference-plus-one-candidate
protocol: each trajectory is evaluated with the cached PDM reference
for its scene, as in model evaluation. Other candidates do not enter
its EP denominator. The protocol is also used by our candidate
re-scoring implementation. The progress-quality bound is derived
in Appendix~\ref{app:progress_matching}.

A fixed reference trajectory $\hat\tau_0$ is generated
by the Stage I planner. The matching objective for each
candidate is its mean absolute pose discrepancy:
\begin{equation}
    D(\tau,\hat\tau_0)
    =
    \frac{1}{24}
    \sum_{t=1}^{8}
    \sum_{j\in\{x,y,\theta\}}
    \left|
        \tau_{t,j}
        -
        \hat\tau_{0,t,j}
    \right|.
    \label{eq:app_expert_matching}
\end{equation}

Heading discrepancies are computed directly from the
corresponding output components, consistently with the
imitation objective. The selected expert minimizes
Eq.~\eqref{eq:app_expert_matching} within
$\mathcal C_\delta(x)$. When the highest-score expert
ties with a minimum-discrepancy candidate, the
highest-score expert is retained.

For the strict-matching control ($\delta=0$), the
candidate set is restricted to trajectories attaining
the scene-wise maximum score:
\begin{equation}
    \begin{aligned}
    \mathcal C_0^{\mathrm{strict}}(x)
    &=\big\{\tau\in\mathcal C(x):\\
    &\qquad S_x(\tau)\geq99,\;
        S_x(\tau)=S_{\max}(x)\big\}.
    \end{aligned}
    \label{eq:app_strict_matching_set}
\end{equation}
The candidate with the smallest discrepancy in this
set is selected. This control allows matching to
resolve ties among exact highest-score candidates
without relaxing the driving-quality requirement;
its NavTest result is reported in Table~\ref{tab:expert_selection}.

The trajectory-length weighting in
Eq.~\eqref{eq:app_weighted_imitation} is used for batch
optimization during training, while offline expert matching
uses the single-scene mean absolute pose discrepancy.

Among the 100,928 training scenes, eligible candidate
sets are nonempty for 98,795 scenes (97.89\%).
Both near-optimal and strict-matching selection use
this same set of eligible scenes. The remaining 2,133
scenes retain their original human expert trajectories.
The resulting supervision caches are kept fixed
throughout Stage II training.

\section{Supplementary Mathematical Analysis}
\label{app:mathematics}

\subsection{Construction and Calibration of Alternative Penalties}
\label{app:alternative_penalties}

To investigate the gradient properties of safety
supervision, we compare alternative penalty functions
and gradient activations while preserving the physical
risk variables, desired safety margins, aggregation
operators, and training configurations.

Let
\begin{equation}
    u=\frac{z}{\beta}
    \label{eq:app_normalized_risk}
\end{equation}
denote the normalized risk, where $z$ is the deviation
from the desired safety margin and $\beta$ controls the
activation scale.

The proposed Softplus penalty and its gradient activation
are
\begin{equation}
    \phi_{\mathrm{soft}}(z)
    =
    A\beta\log(1+e^{z/\beta}),
    \label{eq:app_softplus}
\end{equation}
\begin{equation}
    a_{\mathrm{soft}}(z)
    =
    A\sigma(u).
    \label{eq:app_softplus_activation}
\end{equation}

\paragraph{Probit penalty.}
As an additional smooth bounded activation, we consider
the standard Gaussian cumulative distribution function:
\begin{equation}
    a_{\mathrm{probit}}(z)
    =
    A\Phi(u),
    \label{eq:app_probit_activation}
\end{equation}
where $\Phi$ and $\varphi$ denote the standard normal
cumulative distribution function and probability density
function, respectively. Integrating the activation gives
\begin{equation}
    \phi_{\mathrm{probit}}(z)
    =
    A\beta
    \left[
        u\Phi(u)+\varphi(u)
    \right].
    \label{eq:app_probit_penalty}
\end{equation}
Its activation satisfies
\begin{equation}
    \begin{aligned}
    a_{\mathrm{probit}}(0)&=\frac{A}{2},\quad
    a'_{\mathrm{probit}}(0)=\frac{A}{\beta\sqrt{2\pi}},\\
    \lim_{z\to-\infty}a_{\mathrm{probit}}(z)&=0.
    \end{aligned}
    \label{eq:app_probit_properties}
\end{equation}
It is therefore bounded and increasing, with positive
activation and sensitivity at the desired safety margin.

\paragraph{Hinge penalty.}
The Hinge penalty provides a constant activation
magnitude in the positive-risk region:
\begin{equation}
    \phi_{\mathrm{hinge}}(z)
    =
    A\sigma(1)[z]_+,
    \label{eq:app_hinge}
\end{equation}
where $[z]_+=\max(z,0)$.

For $z\neq0$, its derivative is
\begin{equation}
    a_{\mathrm{hinge}}(z)
    =
    A\sigma(1)\mathbb I[z>0].
    \label{eq:app_hinge_gradient}
\end{equation}

The activation magnitude matches that of Softplus at
$u=1$.

\paragraph{Squared Hinge penalty.}
To obtain an activation that grows linearly with positive
risk, we use
\begin{equation}
    \phi_{\mathrm{sq}}(z)
    =
    \frac{A\sigma(1)}{2\beta}[z]_+^2.
    \label{eq:app_squared_hinge}
\end{equation}

Its derivative is
\begin{equation}
    a_{\mathrm{sq}}(z)
    =
    A\sigma(1)[u]_+,
    \label{eq:app_squared_hinge_gradient}
\end{equation}
which also matches the Softplus activation at $u=1$.

\paragraph{Exponential penalty.}
Consider an exponential penalty of the form
\begin{equation}
    \phi_{\mathrm{exp}}(z)=Ce^{kz}.
    \label{eq:app_exp_general}
\end{equation}

To match the local gradient behavior of Softplus at
the activation center, we impose
\begin{equation}
    a_{\mathrm{exp}}(0)=\frac A2,
    \qquad
    a'_{\mathrm{exp}}(0)=\frac{A}{4\beta}.
    \label{eq:app_exp_calibration}
\end{equation}

Since $a_{\mathrm{exp}}(0)=Ck$ and
$a'_{\mathrm{exp}}(0)=Ck^2$, the calibration gives
\begin{equation}
    k=\frac{1}{2\beta},
    \qquad
    C=A\beta.
    \label{eq:app_exp_parameters}
\end{equation}

The resulting penalty and activation are
\begin{equation}
    \phi_{\mathrm{exp}}(z)
    =
    A\beta e^{z/(2\beta)},
    \label{eq:app_exponential}
\end{equation}
\begin{equation}
    a_{\mathrm{exp}}(z)
    =
    \frac A2e^{u/2}.
    \label{eq:app_exponential_gradient}
\end{equation}

This calibration preserves the activation magnitude and
its first-order variation at the desired safety margin,
while introducing a different growth behavior in the
high-risk region.

\paragraph{Local gradient desaturation.}
To examine the role of bounded activation, we introduce
a local cubic term into the original penalty:
\begin{equation}
    \phi_{\mathrm{desat}}(z)
    =
    \phi_{\mathrm{soft}}(z)
    +
    \frac{A}{12\beta^2}[z-\beta]_+^3.
    \label{eq:app_desaturation_penalty}
\end{equation}

Its derivative is
\begin{equation}
\begin{aligned}
    a_{\mathrm{desat}}(z)
    &=
    a_{\mathrm{soft}}(z)
    +
    \frac{A}{4\beta^2}[z-\beta]_+^2
    \\
    &=
    A\left(
    \sigma(u)+\frac14[u-1]_+^2
    \right).
\end{aligned}
\label{eq:app_desaturation_activation}
\end{equation}

The intervention preserves the original activation for
$u\leq1$ and introduces additional gradient growth
for $u>1$.

\paragraph{Localized Gradient Boost.}
Let $u=z/\beta$. For an interval $[\ell,r]$,
we define a smooth transition function:
\begin{equation}
    t_{\ell,r}(u)
    =
    \operatorname{clip}
    \left(
        \frac{u-\ell}{r-\ell},0,1
    \right),
\end{equation}
and
\begin{equation}
    H_{\ell,r}(u)
    =
    3t_{\ell,r}(u)^2
    -2t_{\ell,r}(u)^3.
\end{equation}
Its integral is
\begin{equation}
    J_{\ell,r}(u)
    =
    (r-\ell)
    \left(
        t_{\ell,r}(u)^3
        -\frac12t_{\ell,r}(u)^4
    \right)
    +[u-r]_+.
\end{equation}

The implemented penalty is
\begin{equation}
    E_{\mathrm{loc}}(u)
    =
    \operatorname{softplus}(u)
    +0.05
    \left(
        J_{a,b}(u)-J_{-3,-2}(u)
    \right),
    \label{eq:app_gradient_floor}
\end{equation}
with activation
\begin{equation}
    a_{\mathrm{loc}}(z)
    =
    \frac{1}{\beta}
    \left[
        \sigma(u)
        +0.05
        \left(
            H_{a,b}(u)-H_{-3,-2}(u)
        \right)
    \right].
\end{equation}

The intervention introduces an additional activation
over a finite normalized-risk interval. The correction
vanishes for $u\leq a$ and $u\geq-2$, preserving the
original Softplus activation in the far field and
around the desired safety boundary.

For DAC, the parameters are
$\beta=0.35$,
$a=-20.36747570$, and
$b=-19.36747570$.
For NC, they are
$\beta=0.30$,
$a=-26.37580252$, and
$b=-25.37580252$.
The interval endpoint is determined by
$b=\min(-4,q_{0.05})$, where $q_{0.05}$
is the fifth percentile of the scene-wise maximum
normalized risk on valid NavTrain scenes,
and $a=b-1$.

The activation magnitude remains bounded, but the
tapering segment over $[-3,-2]$ makes the activation
locally non-monotonic. Thus, it does not satisfy the
monotonicity condition of bounded constraint activation.
The integrated penalty correction can also leave a
constant offset for $u\geq-2$, which may affect
subsequent risk aggregation.

Its far-field behavior remains
\begin{equation}
    \lim_{z\to-\infty}a_{\mathrm{loc}}(z)=0.
    \label{eq:app_gradient_floor_limit}
\end{equation}

\begin{table*}[!t]
    \centering
    \caption{Normalized penalty functions and gradient activations.
    Here, $u=z/\beta$. The Hinge derivative is given away from
    its nondifferentiable point at $u=0$.}
    \label{tab:app_penalty_functions}
    \small
    \setlength{\tabcolsep}{12pt}
    \renewcommand{\arraystretch}{1.35}
    \begin{tabular}{lcc}
        \toprule
        Penalty
        & Normalized penalty $\phi(z)/(A\beta)$
        & Normalized activation $a(z)/A$ \\
        \midrule
        Hinge
        & $\sigma(1)[u]_+$
        & $\sigma(1)\mathbb I[u>0]$
        \\
        Squared Hinge
        & $\dfrac{\sigma(1)}{2}[u]_+^2$
        & $\sigma(1)[u]_+$
        \\
        Exponential
        & $e^{u/2}$
        & $\dfrac12e^{u/2}$
        \\
        Desaturation
        & $\log(1+e^u)+\dfrac1{12}[u-1]_+^3$
        & $\sigma(u)+\dfrac14[u-1]_+^2$
        \\
        Probit
        & $u\Phi(u)+\varphi(u)$
        & $\Phi(u)$
        \\
        Softplus (Ours)
        & $\log(1+e^u)$
        & $\sigma(u)$
        \\
        \bottomrule
    \end{tabular}
\end{table*}

Table~\ref{tab:app_penalty_functions} summarizes the
normalized expressions of the penalty functions.
In the penalty-design ablations, only the outer penalty
functions of DAC and NC are replaced. The physical
risk variables, directional weights, risk aggregation,
and TTC objective remain unchanged. The localized gradient-boost variant is specified
through its penalty and activation in
Eq.~\eqref{eq:app_gradient_floor}.

\subsection{Mathematical Properties of Penalty Gradients}
\label{app:gradient_properties}

\begin{figure*}[!t]
    \centering
    \includegraphics[width=0.94\textwidth]
        {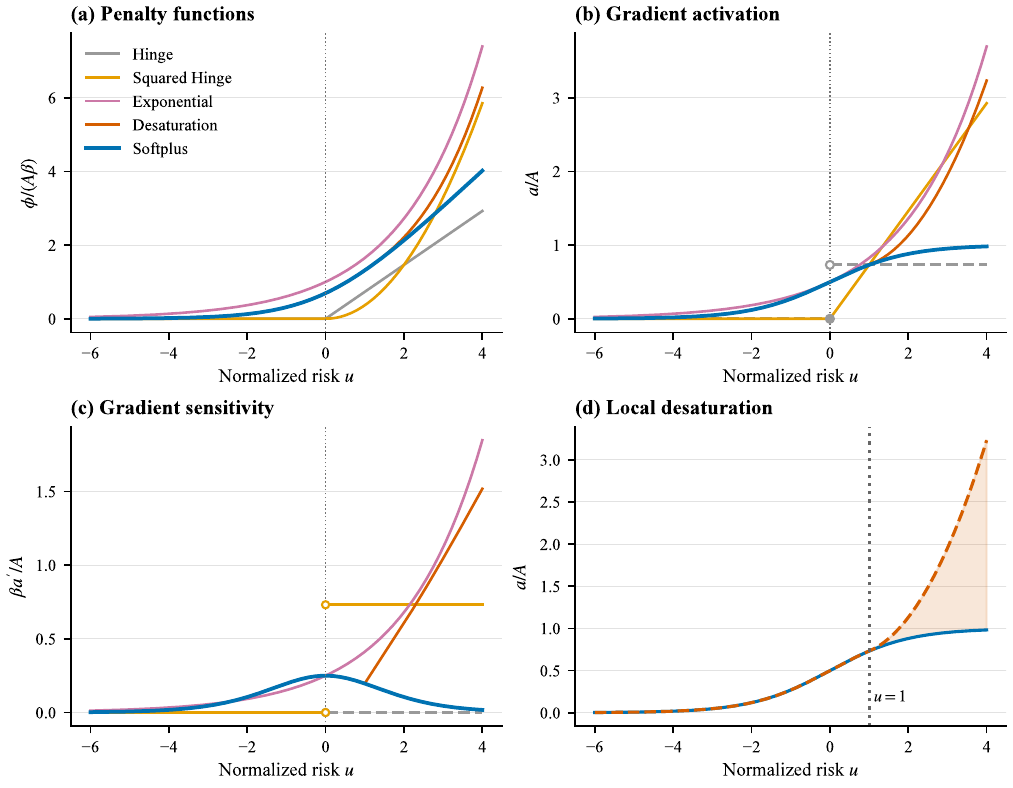}
    \caption{
    Mathematical properties of alternative safety penalties.
    (a) Normalized penalty functions.
    (b) Gradient activations.
    (c) Gradient sensitivities.
    (d) Local gradient desaturation, which preserves the
    original activation for $u\leq1$ and introduces
    additional gradient growth above the intervention
    threshold.
    }
    \label{fig:app_penalty_properties}
\end{figure*}

The three gradient design principles introduced in the
main text characterize the behavior of safety supervision
around the desired safety margin, in sufficiently safe
regions, and under high-risk conditions.

For the Hinge penalty, the activation is bounded and
vanishes in the negative-risk region. Its derivative,
however, is discontinuous across the activation boundary.
Consequently, it does not provide a smooth response
around the desired safety margin.

The Squared Hinge penalty has a continuous first derivative,
but satisfies
\begin{equation}
    a_{\mathrm{sq}}(0)=0,
    \qquad
    \lim_{z\to+\infty}
    a_{\mathrm{sq}}(z)=+\infty.
    \label{eq:app_squared_hinge_properties}
\end{equation}

It therefore lacks a positive activation at the desired
margin and a finite global activation upper bound.

The Exponential penalty satisfies the local calibration
conditions
\begin{equation}
    a_{\mathrm{exp}}(0)=\frac A2,
    \qquad
    a'_{\mathrm{exp}}(0)=\frac{A}{4\beta},
\end{equation}
together with
\begin{equation}
    \lim_{z\to-\infty}
    a_{\mathrm{exp}}(z)=0.
\end{equation}

Its activation nevertheless grows without bound as
$z\to+\infty$.

For Local Gradient Desaturation, differentiating
Eq.~\eqref{eq:app_desaturation_activation} gives
\begin{equation}
    a'_{\mathrm{desat}}(z)
    =
    a'_{\mathrm{soft}}(z)
    +
    \frac{A}{2\beta^2}[z-\beta]_+.
    \label{eq:app_desaturation_sensitivity}
\end{equation}

The difference between the two activation functions is
\begin{equation}
\begin{aligned}
    &a_{\mathrm{desat}}(z)-a_{\mathrm{soft}}(z)
    \\
    &\quad=
    \begin{cases}
        0, & z\leq\beta,\\[2mm]
        \dfrac A4(u-1)^2, & z>\beta.
    \end{cases}
\end{aligned}
\label{eq:app_desaturation_difference}
\end{equation}

Thus, Desaturation preserves boundary sensitivity and
far-field gradient decay while modifying the bounded
activation property in the high-risk region.

\begin{table*}[!t]
    \centering
    \caption{Comparison of the mathematical properties of
    different penalty gradients. For Hinge, boundedness
    refers to its activation magnitude away from the
    nondifferentiable point, or equivalently to its
    subgradient magnitude.}
    \label{tab:app_gradient_properties}
    \small
    \setlength{\tabcolsep}{10pt}
    \renewcommand{\arraystretch}{1.12}
    \begin{tabular}{lccc}
        \toprule
        Penalty
        & Boundary sensitivity
        & Far-field decay
        & Bounded activation \\
        \midrule
        Hinge
        & $\times$ & $\checkmark$ & $\checkmark$ \\
        Squared Hinge
        & $\times$ & $\checkmark$ & $\times$ \\
        Exponential
        & $\checkmark$ & $\checkmark$ & $\times$ \\
        Desaturation
        & $\checkmark$ & $\checkmark$ & $\times$ \\
        Localized Gradient Boost
        & $\checkmark$ & $\checkmark$ & $\times$ \\
        Probit
        & $\checkmark$ & $\checkmark$ & $\checkmark$ \\
        Softplus (Ours)
        & $\checkmark$ & $\checkmark$ & $\checkmark$ \\
        \bottomrule
    \end{tabular}
\end{table*}

Figure~\ref{fig:app_penalty_properties} visualizes the
original penalty constructions, gradient activations,
and gradient sensitivities. Table~\ref{tab:app_gradient_properties}
also includes the Localized Gradient Boost and Probit activations.
Both Softplus and Probit satisfy the three qualitative
gradient design principles; the empirical comparison
below examines how their different transition profiles
affect driving performance.

The localized gradient-boost variant preserves
boundary sensitivity and far-field gradient decay,
as its activation correction is confined to a finite
normalized-risk interval. However, its tapering
segment introduces local non-monotonicity, violating
the monotonicity requirement of bounded constraint
activation, while the activation magnitude remains
bounded. Its NavTest PDMS is 91.2301, compared with
92.2628 for Softplus.

The Probit variant achieves a NavTest PDMS of 91.9995
and produces 378 zero-score scenes, compared with
92.2628 PDMS and 347 zero-score scenes for Softplus.
Paired scene analysis identifies 63 newly zero-score
scenes and 32 recovered scenes. Among the newly
zero-score cases, 48 are DAC-related and 15 are
NC-related; among the recovered cases, 18 recover
DAC and 14 recover NC. The metric-wise decomposition
attributes 0.2534 of the 0.2632-point PDMS decrease
to DAC changes. These results show that satisfying
the three qualitative properties does not uniquely
determine the empirical performance of an activation;
its detailed transition profile also matters.

These analytical comparisons provide a common basis
for investigating the effects of different gradient
properties on physical safety supervision.

\subsection{Gradient Analysis of Aggregated Safety Penalties}
\label{app:aggregated_gradients}

The gradient design principles characterize the activation
of individual physical margin penalties. In the complete
safety objectives, local risks are further combined
through risk aggregation and state-dependent weights.

Consider the aggregation operator
\begin{equation}
    \mathcal A_\gamma(\boldsymbol v)
    =
    \sum_{j=1}^{N}p_jv_j,
    \qquad
    p_j
    =
    \frac{e^{v_j/\gamma}}
         {\sum_k e^{v_k/\gamma}}.
\end{equation}

The derivative of the aggregation weight is
\begin{equation}
    \frac{\partial p_j}{\partial v_k}
    =
    \frac{p_j}{\gamma}
    \left(\mathbb I[j=k]-p_k\right).
    \label{eq:app_aggregation_weight_derivative}
\end{equation}

Consequently,
\begin{equation}
\begin{aligned}
    \frac{\partial\mathcal A_\gamma}{\partial v_k}
    &=
    p_k+
    \sum_j v_j
    \frac{\partial p_j}{\partial v_k}
    \\
    &=
    p_k
    \left(
    1+\frac{v_k-\mathcal A_\gamma(\boldsymbol v)}
             {\gamma}
    \right).
\end{aligned}
\label{eq:app_aggregation_partial}
\end{equation}

Applying the chain rule yields the trajectory gradient
\begin{equation}
\boxed{
\begin{aligned}
    \nabla_\tau\mathcal A_\gamma
    =
    \sum_k
    p_k
    \left(
    1+\frac{v_k-\mathcal A_\gamma}{\gamma}
    \right)
    \nabla_\tau v_k.
\end{aligned}
}
\label{eq:app_aggregation_gradient}
\end{equation}

The contribution of a local risk depends on its aggregation
weight and relative magnitude. In particular, the partial
derivative is negative when
$v_k<\mathcal A_\gamma(\boldsymbol v)-\gamma$.

For an unweighted local penalty
$v_k=\phi(z_k)$, the complete gradient becomes
\begin{equation}
\begin{aligned}
    \nabla_\tau\mathcal A_\gamma
    ={}&
    \sum_k
    p_k
    \left(
    1+\frac{v_k-\mathcal A_\gamma}{\gamma}
    \right)
    \\
    &\cdot
    a(z_k)\nabla_\tau z_k.
\end{aligned}
\label{eq:app_aggregated_margin_gradient}
\end{equation}

The nested DAC aggregation follows the same chain rule
at both the footprint and temporal aggregation levels.

For the direction-weighted NC penalty
$v_k=w_k^{\mathrm{dir}}\phi(z_k)$, the local gradient
is
\begin{equation}
\begin{aligned}
    \nabla_\tau v_k
    ={}&
    w_k^{\mathrm{dir}}a(z_k)\nabla_\tau z_k
    \\
    &+
    \phi(z_k)\nabla_\tau w_k^{\mathrm{dir}}.
\end{aligned}
\label{eq:app_weighted_margin_gradient}
\end{equation}

Similarly, the gradient of the fused TTC risk is
\begin{equation}
\begin{aligned}
    \nabla_\tau
    \left(
    r_k^{\mathrm{brake}}w_k^{\mathrm{proj}}
    \right)
    ={}&
    w_k^{\mathrm{proj}}
    \nabla_\tau r_k^{\mathrm{brake}}
    \\
    &+
    r_k^{\mathrm{brake}}
    \nabla_\tau w_k^{\mathrm{proj}}.
\end{aligned}
\label{eq:app_fused_ttc_gradient}
\end{equation}

The complete trajectory gradient therefore depends on
the physical risk geometry, scalar gradient activation,
aggregation structure, and state-dependent weights.
Bounded scalar activation controls the direct gradient
contribution of each margin penalty, while the complete
gradient also reflects the geometric and aggregation
terms.

The following empirical analysis investigates these
properties on actual driving trajectories.


\subsection{Aggregation-Gradient Diagnostic}
\label{app:aggregation_diagnostic}
On fixed predictions from the Stage I planner, we compare
its weighted safety gradient with a diagnostic gradient that
replaces negative aggregation partial derivatives in
Eq.~\eqref{eq:app_aggregation_partial} by zero. The forward
risk values, geometric Jacobians, and all other derivatives
are held fixed; for DAC, clipping is applied at both the
footprint and temporal aggregation levels. A reversal is
recorded when the cosine similarity of the original and
diagnostic trajectory gradients is negative, using pairs with
both norms greater than $10^{-10}$. The comparisons use
8-by-3 pose gradients and the Stage II loss weights.
\begin{table}[!t]
\centering
\small
\caption{Opposing original and clipped aggregation gradients
(number of reversals / valid scenes).}
\label{tab:app_reversal_terms}
\begin{tabular}{lrr}
\toprule
Term & NavTrain & NavTest \\
\midrule
DAC & 12 / 4,955 & 19 / 12,078 \\
NC & 0 / 4,311 & 3 / 10,110 \\
TTC & 0 / 2,402 & 3 / 5,570 \\
Total & 14 / 4,992 & 32 / 12,124 \\
\bottomrule
\end{tabular}
\end{table}

\begin{table}[!t]
\centering
\small
\caption{Total gradient reversals by risk interval (reversals / valid scenes).}
\label{tab:app_reversal_risk}
\begin{tabular}{lrr}
\toprule
Risk & NavTrain & NavTest \\
\midrule
$u\leq-3$ & 0 / 1,013 & 0 / 2,334 \\
$(-3,-1]$ & 0 / 1,408 & 0 / 3,363 \\
$(-1,0]$ & 2 / 1,020 & 2 / 2,563 \\
$(0,1]$ & 10 / 1,286 & 25 / 2,903 \\
$(1,3]$ & 2 / 262 & 5 / 862 \\
$u>3$ & 0 / 3 & 0 / 99 \\
\bottomrule
\end{tabular}
\end{table}

Tables~\ref{tab:app_reversal_terms} and~\ref{tab:app_reversal_risk}
report the reversals by term and by risk level, respectively.
Thirty of the 32 total reversals on NavTest occur at
$0<u\leq3$. Risk levels follow the definition in
Appendix~\ref{app:joint_gradients}. In the separate
trained-model comparison against LogSumExp, the EP
difference is not significant.

\subsection{Mathematical Foundations of Progress-Oriented Matching}
\label{app:progress_matching}

\paragraph{Endpoint progress and structured supervision.}
Write $z_t$ for a predicted rear-axle pose, $c(z_t)$ for the
corresponding vehicle center, and $\ell_x$ for centerline projection
arc length. Our historical scalar progress proxy used
\begin{equation}
    \widetilde P_x(\tau)=[\ell_x(c(z_T))-\ell_x(c(z_0))]_+,
\end{equation}
where $[a]_+=\max(a,0)$ and $z_0$ is fixed. Given a cached reference
progress $R_x$, the per-scene scalar cost was
\begin{equation}
    \mathcal L_P(\tau)=
    \begin{cases}
       [1-\widetilde P_x(\tau)/R_x]_+, & R_x>5\,\mathrm{m},\\
       0, & R_x\leq 5\,\mathrm{m}.
    \end{cases}
    \label{eq:app_endpoint_progress}
\end{equation}
This proxy depends on the final pose alone, hence its direct
trajectory-space partial derivatives with respect to $z_t$ vanish
for $t<T$. At differentiable points with positive, unsaturated
progress and $R_x>5\,\mathrm{m}$, its terminal derivative is
$-\nabla_{z_T}\widetilde P_x/R_x$. The shared network parameters
and other losses can still change intermediate poses. In contrast,
pose matching supplies direct supervision across the horizon.
The proxy is defined on input poses rather than simulator rollouts;
this terminal-support property does not assert that simulated
progress or all scalar progress objectives depend only on $z_T$.
Appendix~\ref{app:scalar_progress_exploration} reports the historical
exploration of this proxy.

If the ideal constrained problem has an optimizer and
$\tau^E\in\mathcal T_x^*=\arg\max_{\tau\in\mathcal F_x}P_x(\tau)$,
then
\begin{equation}
    \arg\min_{\tau\in\mathcal F_x}\|\tau-\tau^E\|_1
    =\{\tau^E\}\subseteq\mathcal T_x^*.
    \label{eq:app_exact_matching}
\end{equation}
Exact matching thus inherits the feasibility and progress of that
particular solution. For an approximate feasible expert,
$P_x^*-P_x(\hat\tau)=\varepsilon_P+P_x(\tau^E)-P_x(\hat\tau)$
implies Eq.~\eqref{eq:progress_bound} directly. This is an upper
bound on the objective difference, which need not be nonnegative
when the prediction is infeasible. The scored candidates used in
our method are selected by PDMS rather than by optimality in this
ideal constrained problem.

\paragraph{Progress quality under composite scoring.}
Write $s_x=S_x/100$ and $p_x=\mathrm{EP}_x$, with all subscores in
$[0,1]$. Under the standard five-component NAVSIM PDMS
aggregation~\citep{dauner2024navsim},
\begin{equation}
    s_x=\mathrm{NC}\,\mathrm{DAC}\,
    \frac{5p_x+5\mathrm{TTC}+2\mathrm C}{12}.
    \label{eq:app_pdms_progress}
\end{equation}
Since the multiplicative factors and other subscores are at most
one, $s_x\leq(5p_x+7)/12$, giving
\begin{equation}
    1-p_x(\tau)\leq\frac{12}{5}(1-s_x(\tau)).
    \label{eq:app_score_progress_bound}
\end{equation}
Thus $S_x\geq99$ implies $p_x\geq0.976$. Likewise,
$1-\mathrm{TTC}\leq(12/5)(1-s_x)$,
$1-\mathrm C\leq6(1-s_x)$, and $\mathrm{NC},\mathrm{DAC}\geq s_x$.
These bounds describe evaluated driving quality, not optimality
of physical travel distance. The threshold applies to the
98,795 selected experts (Appendix~\ref{app:expert_implementation}).

\paragraph{Safety-gated progress error bound.}
Let $P_x(\tau)\geq0$ be the official ungated, nonnegative
route-projection progress after trajectory simulation, and
$m_x(\tau)=\mathrm{NC}_x(\tau)\mathrm{DAC}_x(\tau)$.
Write $r_x$ for the gated progress of the fixed reference.
In the reference-plus-one-candidate protocol (Appendix~\ref{app:expert_implementation}),
put $a=m_x(\tau)P_x(\tau)$ and $D=\max(a,r_x)$. The official
scorer uses $p_x=a/D$ for $D>5\,\mathrm{m}$ and
$p_x=\mathbb I[m_x(\tau)>0]$ otherwise. Equivalently,
\begin{equation}
 p_x(\tau)=
 \begin{cases}
 \min\{m_x(\tau)P_x(\tau)/r_x,1\}, & r_x>5\,\mathrm{m},\\
 \mathbb I[m_x(\tau)>0], & r_x\leq5\,\mathrm{m}.
 \end{cases}
 \label{eq:app_ep_piecewise}
\end{equation}
For the second branch, if $a>5\,\mathrm{m}$, then $D=a$ and
$p_x=1$; otherwise the special low-progress rule applies.
This follows the NAVSIM v1.1 scoring implementation\footnote{\url{https://github.com/autonomousvision/navsim/blob/v1.1/navsim/planning/simulation/planner/pdm_planner/scoring/pdm_scorer.py}}
with the default progress threshold and metric weights.
Define the ungated scalar normalization
\begin{equation}
 q_x(u)=\begin{cases}\min\{u/r_x,1\},&r_x>5\,\mathrm{m},\\
 1,&r_x\leq5\,\mathrm{m},\end{cases}\quad u\geq0.
\end{equation}
The function $q_x$ is nondecreasing and Lipschitz on $[0,\infty)$,
with $L_x=1/r_x$ in the first branch and $0$ in the second,
so $L_x\leq 0.2\,\mathrm{m}^{-1}$. For $a'\geq0$ and $m\in[0,1]$,
$m\min\{a',1\}\leq\min\{ma',1\}\leq\min\{a',1\}$.
Together with $m\leq\mathbb I[m>0]\leq1$ in the low-reference
branch, this proves
\begin{equation}
 m_x(\tau)q_x(P_x(\tau))\leq p_x(\tau)\leq q_x(P_x(\tau)).
\end{equation}
By monotonicity and Lipschitz continuity of $q_x$,
\begin{equation}
 \begin{aligned}
 p_x(\hat\tau)&\geq m_x(\hat\tau)q_x(P_x(\hat\tau))\\
 &\geq m_x(\hat\tau)\big[q_x(P_x(\tau^E))-L_x\Delta P_x^-\big]\\
 &\geq m_x(\hat\tau)\big[p_x(\tau^E)-L_x\Delta P_x^-\big].
 \end{aligned}
\end{equation}
Here $\Delta P_x^-=[P_x(\tau^E)-P_x(\hat\tau)]_+$ as in
Section~\ref{sec:foundation}. Applying Eq.~\eqref{eq:app_score_progress_bound}
and subtracting from one proves Eq.~\eqref{eq:score_matching_bound}.
The result holds for the same scene and reference regardless of
changes in safety gating or projection branches. It can be loose,
including the trivial bound of one when $m_x(\hat\tau)=0$.
If the local, one-sided condition $\Delta P_x^-\leq K_{P,x}
\|\hat\tau-\tau^E\|_1$ also holds, it yields
\begin{equation}
 \begin{aligned}
 1-p_x(\hat\tau)&\leq 1-m_x(\hat\tau)\\
 &\quad+m_x(\hat\tau)\big[\tfrac{12}{5}(1-s_x(\tau^E))\\
 &\qquad\qquad+L_xK_{P,x}\|\hat\tau-\tau^E\|_1\big].
 \end{aligned}
 \label{eq:app_matching_progress_bound}
\end{equation}
The quality threshold bounds expert deficit; the trajectory loss
targets final matching error, while the safety penalties provide
corrective gradients. Initial compatibility is a separate quantity
controlled by Eq.~\eqref{eq:expert_properties}.

\paragraph{Local regularity of route progress.}
Let $y_x(\tau)$ be the simulated terminal vehicle center and $y_0$
the fixed initial center. For a finite piecewise-linear centerline,
$P_x(\tau)=[\ell_x(y_x(\tau))-\ell_x(y_0)]_+$.
Suppose the expert endpoint $y^E=y_x(\tau^E)$ has a unique nearest
segment $j^*$ in the finite collection of nondegenerate segments
(zero-length segments can be discarded) and distance gap
\begin{equation}
 \gamma_x=\min_{j\ne j^*}(d_j(y^E)-d_{j^*}(y^E))>0,
\end{equation}
where $d_j$ is Euclidean distance to segment $j$. Each $d_j$ is
1-Lipschitz by the triangle inequality. For $\|y-y^E\|_2<\gamma_x/2$,
$d_j(y)-d_{j^*}(y)\geq\gamma_x-2\|y-y^E\|_2>0$, so the nearest
segment remains unchanged. On this segment the arc-length projection
is $a_j+\operatorname{clip}(v_j^\top(y-b_j),0,l_j)$, where $a_j$
is the cumulative starting arc length, $b_j$ the segment start,
$v_j$ its unit tangent and $l_j$ its length. Clipping and the positive
part are nonexpansive, yielding
\begin{equation}
 |P_x(\tau)-P_x(\tau^E)|\leq\|y_x(\tau)-y^E\|_2
 \label{eq:app_projection_regularity}
\end{equation}
whenever the simulated endpoint lies in this neighborhood.
If additionally the terminal simulator map obeys the local anchored
bound $\|y_x(\tau)-y^E\|_2\leq K_{\mathrm{sim},x}\|\tau-\tau^E\|_1$,
then the one-sided input-space condition follows with
$K_{P,x}=K_{\mathrm{sim},x}$. The geometric argument establishes a
sufficient condition in simulated endpoint space; the latter
input-space condition is a separate conditional implication.

\paragraph{Empirical perturbation analysis.}
We sample 1,000 of the 98,795 eligible NavTrain experts without
replacement (seed 20261214). Each of the eight future positions
is perturbed along an independently sampled uniform planar
direction at a fixed displacement magnitude; the same directions
are reused across five magnitudes, with headings unchanged.
The original and perturbed poses are evaluated by the official
simulator and scorer (6,000 evaluations). We measure the finite
response ratio
\begin{equation}
 R=\frac{|P_x(\tau^E+\Delta\tau)-P_x(\tau^E)|}{\|\Delta\tau\|_1},
\end{equation}
using the sum of absolute input changes, not their mean.
Table~\ref{tab:app_progress_perturbation} retains all 5,000 pairs.

\begin{table}[!htbp]
 \centering\small
 \caption{Finite route-progress response to expert pose perturbations.
 Each row contains 1,000 pairs; Jump counts absolute progress changes
 exceeding 3 m. No observations are excluded.}
 \label{tab:app_progress_perturbation}
 \setlength{\tabcolsep}{3pt}
 \begin{tabular}{@{}rrrrrr@{}}
 \toprule
 Scale (m)&Median&P95&P99&Max&Jump\\
 \midrule
 0.01&0.0729&0.1900&0.2229&0.2681&0\\
 0.05&0.0735&0.1921&0.2201&187.4074&1\\
 0.10&0.0739&0.1900&0.2198&93.7743&1\\
 0.25&0.0737&0.1888&0.2224&37.5863&2\\
 0.50&0.0733&0.1906&0.2220&18.8594&2\\
 \bottomrule
 \end{tabular}
\end{table}

Typical ratios are stable across scales. Six pairs in two scenes
exhibit changes exceeding 90 m due to nearest-centerline projection
switches; the remaining 4,994 have ratios at most 0.269 and absolute
progress changes at most 1.272 m. In one scene, a 0.05 m perturbation
per anchor moves the simulated endpoint by 0.071 m but changes its
projected arc length from 160.167 to 67.951 m, reducing route progress
by 92.216 m. The competing segment distances change from approximately
4.113 and 4.172 m to 4.173 and 4.140 m. Such a switch is a change in
route coordinate rather than a comparable change in traveled distance.
The sampled responses support local regularity in typical cases but
neither establish a uniform Lipschitz constant nor exclude switches
outside a local neighborhood. Equation~\eqref{eq:score_matching_bound}
remains valid across these changes, using the actual progress difference.

\section{Empirical Analysis of Safety Gradients}
\label{app:empirical_gradients}

\subsection{Empirical Safety Gradient Behavior}
\label{app:gradient_behavior}

\begin{figure*}[!t]
    \centering
    \includegraphics[width=\textwidth]
        {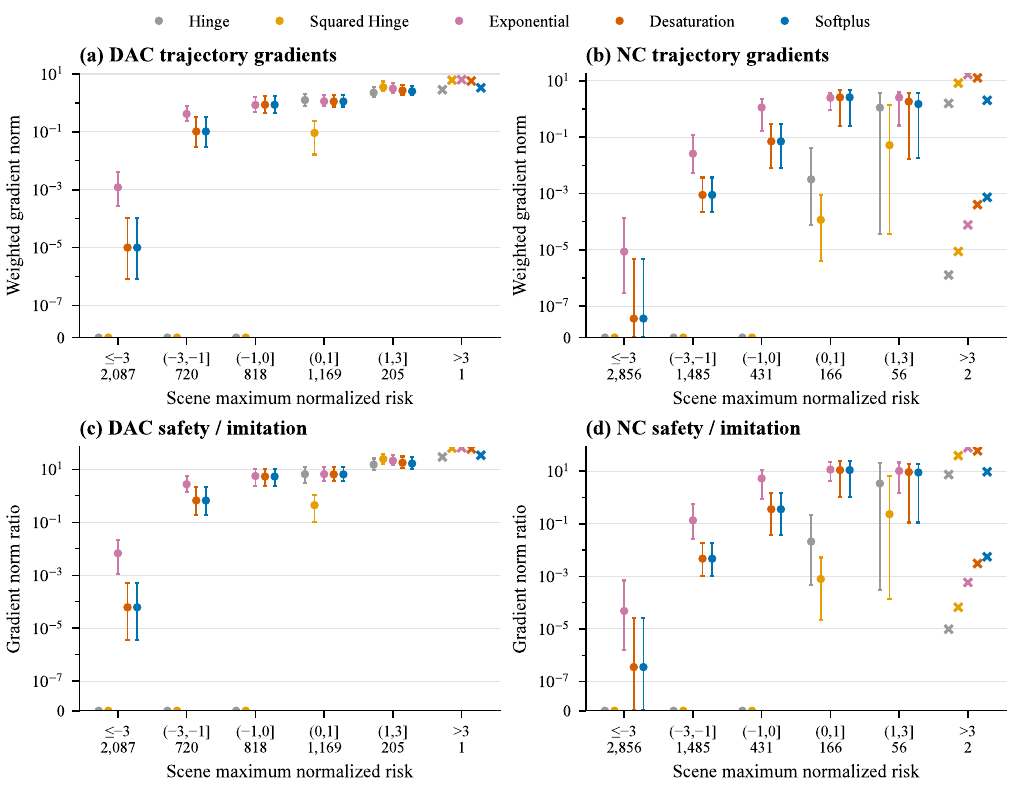}
    \caption{
    Empirical safety gradients across normalized risk
    intervals on 5,000 NavTrain scenes.
    (a,b) Weighted DAC and NC trajectory gradient norms.
    (c,d) Ratios between safety gradients and weighted
    imitation gradients.
    Circles and error bars indicate medians and interquartile
    ranges, respectively.
    Crosses indicate individual observations in the sparsely
    populated high-risk interval.
    The numbers below each interval denote scene counts.
    NC statistics include 4,996 scenes with valid risk inputs.
    }
    \label{fig:app_empirical_gradients}
\end{figure*}

We analyze safety gradients on 5,000 NavTrain scenes using
a common set of predicted trajectories generated by the
Stage I checkpoint with a PDMS of 91.3940. The analysis
uses the fixed Stage II expert cache and the safety
coefficients of the complete method.

For safety component $i$, its weighted trajectory gradient
norm is defined as
\begin{equation}
    G_i
    =
    \left\|
    \alpha_i
    \nabla_{\hat\tau}\mathcal E_i
    \right\|_2.
    \label{eq:app_gradient_norm}
\end{equation}

To characterize its relative optimization strength,
we further consider
\begin{equation}
    R_i=\frac{G_i}{G_{\mathrm{IL}}},
    \label{eq:app_gradient_ratio}
\end{equation}
where $G_{\mathrm{IL}}$ is the corresponding weighted
imitation gradient norm, evaluated on the same prediction
and supervision target.

The imitation weighting follows
Eq.~\eqref{eq:app_weighted_imitation}. In particular,
the contribution of scene $b$ to the batch imitation
gradient is
\begin{equation}
    \nabla_{\hat\tau_b}\mathcal L_{\mathrm{IL}}
    =
    \frac{w_b}{\sum_k w_k}
    \nabla_{\hat\tau_b}D_b.
    \label{eq:app_weighted_il_gradient}
\end{equation}

For comparisons expressed without the common batch
averaging factor, the corresponding scene-level imitation
gradient is
\begin{equation}
    g_{\mathrm{IL},b}
    =
    \frac{Bw_b}{\sum_k w_k}
    \nabla_{\hat\tau_b}D_b.
    \label{eq:app_scene_il_gradient}
\end{equation}

This expression follows directly from the normalized
batch imitation objective and provides the corresponding
scale for comparison with scene-level safety gradients.

Scenes are grouped according to their maximum normalized
risk. DAC statistics include all 5,000 scenes, while
NC statistics include 4,996 scenes with valid risk inputs.

Figure~\ref{fig:app_empirical_gradients} presents the
gradient norms and safety-to-imitation gradient ratios
for the five penalty functions.

\paragraph{Sufficiently safe regions.}
For scenes with maximum normalized risk $u\leq-3$,
the median DAC and NC safety-to-imitation gradient
ratios of Softplus are $6.22\times10^{-5}$ and
$3.54\times10^{-7}$, respectively. Safety supervision
has a weak relative contribution in these regions,
allowing imitation supervision to dominate trajectory
optimization.

\paragraph{Regions around the desired safety margin.}
When the maximum normalized risk enters $(-1,0]$, the
median DAC safety-to-imitation gradient ratio increases
to 5.381. Hinge and Squared Hinge remain inactive
before the activation boundary.

For NC, the median ratio reaches 11.033 in the
$(0,1]$ interval. These observations demonstrate that
continuous safety supervision provides substantial
corrective gradients as the predicted trajectory
approaches or enters critical risk regions.

\begin{table}[!t]
    \centering
    \caption{Median safety-to-imitation gradient ratios
    for the proposed penalty. The sparsely populated
    interval $u>3$ is visualized separately in
    Figure~\ref{fig:app_empirical_gradients}.}
    \label{tab:app_gradient_ratios}
    \small
    \setlength{\tabcolsep}{5pt}
    \renewcommand{\arraystretch}{1.12}
    \begin{tabular}{lcc}
        \toprule
        Risk interval & DAC & NC \\
        \midrule
        $u\leq-3$
        & $6.22\times10^{-5}$
        & $3.54\times10^{-7}$ \\
        $(-3,-1]$ & 0.669 & 0.005 \\
        $(-1,0]$  & 5.381 & 0.358 \\
        $(0,1]$   & 6.487 & 11.033 \\
        $(1,3]$   & 16.557 & 8.944 \\
        \bottomrule
    \end{tabular}
\end{table}

\paragraph{High-risk regions.}
Exponential and Desaturation introduce continued
scalar gradient growth as risk increases, whereas the
Softplus activation approaches its upper bound.
The resulting trajectory gradients additionally depend
on the underlying risk geometry and aggregation
structure, as characterized in
Section~\ref{app:aggregated_gradients}.

Overall, the empirical gradients demonstrate a
state-dependent balance between safety and imitation
supervision: weak safety corrections in sufficiently
safe regions and substantial corrective signals around
critical safety margins.


\subsection{Joint Safety and Imitation Gradients}
\label{app:joint_gradients}
We replay the 5,000 NavTrain scenes used in
Appendix~\ref{app:gradient_behavior} with fixed Stage I
predictions, near-optimal targets (including human fallback),
physical risk inputs, and Stage II loss coefficients. The
alternative activations modify only the DAC and NC outer
penalties; TTC retains its fused formulation. We use the
weighted imitation objective in Eq.~\eqref{eq:app_weighted_imitation}.

For the total safety gradient $g_s$ and imitation gradient
$g_{\mathrm{IL}}$, Eq.~\eqref{eq:joint_gradient} measures the
first-order change along their joint trajectory-space direction.
We require both norms to exceed $10^{-10}$, define conflict
by $c<0$, and treat $|q|\leq10^{-6}$ as neutral. For each
safety component, $q$ uses that weighted component and IL;
its change along the complete joint direction is computed
separately by $-\langle g_i,g_s+g_{\mathrm{IL}}\rangle$.
These are directional derivatives on fixed trajectories.

Scene risk is the maximum normalized margin deficit over
valid positions: $(0.5-d)/0.35$ for DAC, $(0.5-d)/0.30$
for NC, and $(0.10-\bar d^{\mathrm{proj}})/0.20$ for the TTC
projection gate. Total risk $u$ is the maximum of these
three quantities. We use six right-closed intervals, as in
Table~\ref{tab:app_joint_risk}. The TTC risk bin is based on
the projection gate rather than the full fused braking term.

\begin{table*}[!t]
\centering
\small
\caption{Total Softplus gradient statistics across NavTrain risk intervals.
Conflict counts scenes with $c<0$; corrected counts conflicting scenes with
$q>10^{-6}$; adverse counts $q<-10^{-6}$.}
\label{tab:app_joint_risk}
\setlength{\tabcolsep}{10pt}
\begin{tabular}{lrrrrr}
\toprule
Risk & Valid & Median $r$ & Conflict & Corrected & Adverse \\
\midrule
$u\leq-3$ & 1,013 & $2.14\times10^{-4}$ & 594 & 5 & 589 \\
$(-3,-1]$ & 1,408 & 0.0561 & 791 & 309 & 482 \\
$(-1,0]$ & 1,020 & 3.75 & 625 & 578 & 47 \\
$(0,1]$ & 1,287 & 6.87 & 690 & 680 & 10 \\
$(1,3]$ & 264 & 15.3 & 137 & 133 & 4 \\
$u>3$ & 3 & 17.2 & 1 & 1 & 0 \\
\midrule
All & 4,995 & 1.315 & 2,838 & 1,706 & 1,132 \\
\bottomrule
\end{tabular}
\end{table*}

Table~\ref{tab:app_joint_risk} shows that 1,706 of 2,838
conflicts retain a safety-loss descent direction. The
adverse fraction falls from 58.14\% for $u\leq-3$, where
median safety-to-IL gradient ratio is small, to 4.61\%
at $-1<u\leq0$ and 0.78\% at $0<u\leq1$. The highest
risk bin contains three valid observations. Varying the
norm threshold from $10^{-12}$ to $10^{-6}$ gives adverse
fractions of 22.68\% and 21.78\%, respectively.

\begin{figure*}[!t]
\centering
\includegraphics[width=0.92\textwidth]{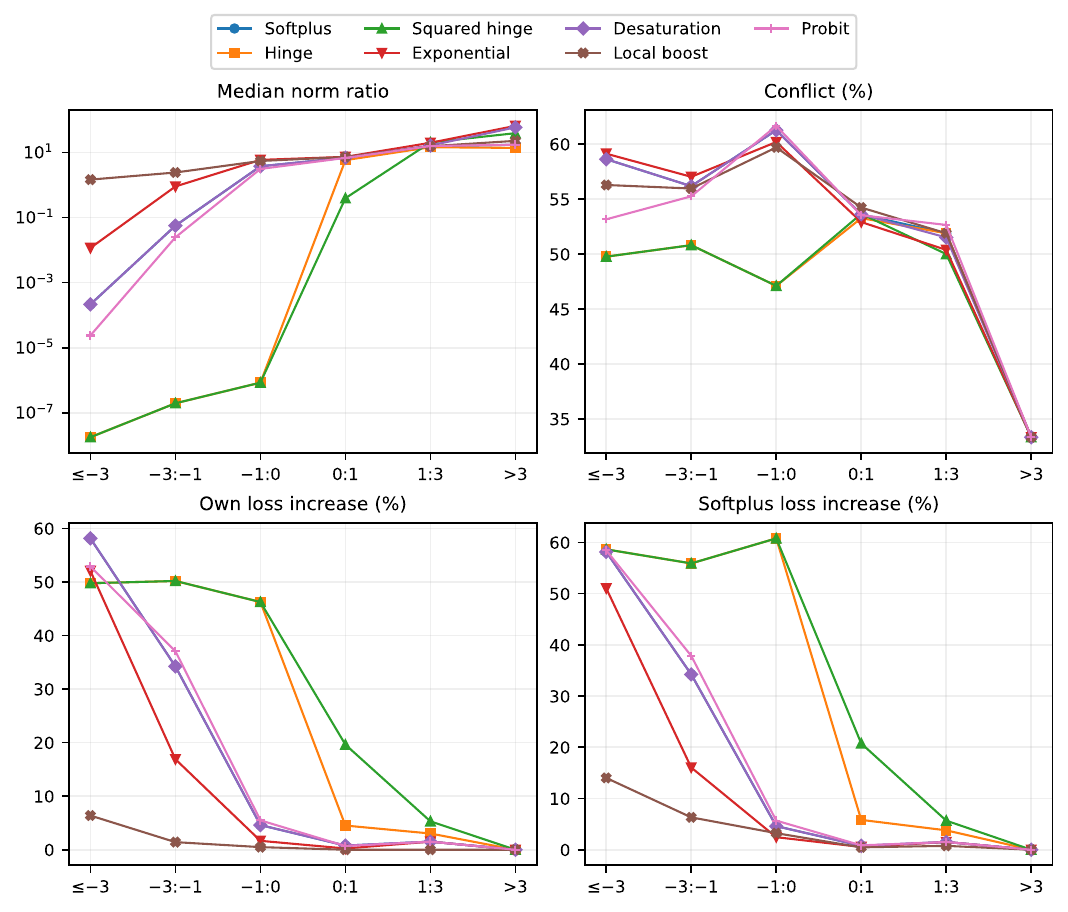}
\caption{Joint trajectory-gradient behavior across normalized risk intervals.
Top: median safety-to-imitation norm ratio and conflict rate. Bottom: adverse
directions for each design's own loss and the common Softplus reference.}
\label{fig:app_joint_gradients}
\end{figure*}

\paragraph{Common reference comparison.}
For each penalty design $k$, we use the fixed Softplus
safety gradient as a common reference and compute
\begin{equation}
 D_k=-\langle g_s^{\mathrm{soft}},\,
              g_s^{(k)}+g_{\mathrm{IL}}\rangle.
\end{equation}
The reference adverse rate is evaluated on the same 4,995
valid Softplus scenes, including cases where an alternative
safety gradient is zero. Table~\ref{tab:app_joint_variants}
reports total-gradient statistics and the all-scene mean
reference derivative. Figure~\ref{fig:app_joint_gradients}
shows the risk dependence of these quantities.

\begin{table*}[!t]
\centering
\small
\caption{Joint gradient comparison across penalty designs. Conflict, corrected,
and own adverse rates use each design's valid scenes. Reference adverse uses
fixed Softplus-valid scenes; mean $D_k$ uses all 5,000 scenes.}
\label{tab:app_joint_variants}
\setlength{\tabcolsep}{7pt}
\begin{tabular}{lrrrrrr}
\toprule
Design & Valid & Conflict (\%) & Corrected (\%) & Own adverse (\%) & Ref. adverse (\%) & Mean $D_k$ \\
\midrule
Softplus & 4,995 & 56.82 & 34.15 & 22.66 & 22.66 & -2.5079 \\
Hinge & 3,153 & 51.13 & 24.29 & 26.83 & 41.76 & -1.5506 \\
Squared hinge & 3,153 & 51.13 & 17.95 & 33.17 & 45.71 & -1.0484 \\
Exponential & 5,000 & 56.68 & 40.84 & 15.84 & 15.60 & -2.6542 \\
Desaturation & 4,995 & 56.80 & 34.13 & 22.66 & 22.66 & -2.5663 \\
Local boost & 5,000 & 56.12 & 54.32 & 1.80 & 5.45 & -2.2743 \\
Probit & 4,725 & 55.68 & 34.86 & 20.83 & 23.98 & -2.4619 \\
\bottomrule
\end{tabular}
\end{table*}

Near the boundary, both hinge variants increase the reference
loss in 60.78\% of scenes, compared with 4.61\% for Softplus.
Exponential and Desaturation produce larger mean reference
loss decreases than Softplus, while Local Boost has the lowest
reference adverse rate. These differences distinguish local
correction frequency and magnitude from the final planning
performance in Table~\ref{tab:penalty_design}.

Across all seven penalty references, Local Boost has a lower
reference-loss increase rate than Softplus, both on each
reference's valid set and on the 3,153 common valid scenes.
On the reference-specific sets, these rates range from
1.80--9.17\% and 19.37--23.54\%, respectively. The comparison
uses the same fixed Stage I trajectories and measures changes
in surrogate losses.

\paragraph{Single-step AdamW diagnostic.}
We sample 160 distinct batches of 32 scenes from Stage II epoch 3
and replay one AdamW step per batch from the final epoch-3
checkpoint, restoring the model, optimizer and random state each
time. The learning rate is $4.1094\times10^{-6}$, weight decay
$10^{-4}$, and clipping threshold 1. We compare the sign of
$-q\|g_s\|_2^2$ in Eq.~\eqref{eq:joint_gradient} with the
measured change in weighted safety loss after each step, using
5,115 valid scenes and the same pre-update risk bins.

\begin{table*}[!t]
\centering
\small
\caption{Independent AdamW steps from the final Stage II checkpoint.
Predicted and actual denote the percentages of scenes with safety-loss
descent; agreement compares their signs. Mean $\Delta\mathcal E_s$
is the measured post-step minus pre-step safety loss.}
\label{tab:app_adamw_step}
\setlength{\tabcolsep}{8pt}
\begin{tabular}{lrrrrr}
\toprule
Risk & Valid & Predicted (\%) & Actual (\%) & Agreement (\%) & Mean $\Delta\mathcal E_s$ \\
\midrule
$u\leq-3$ & 1,069 & 39.10 & 34.33 & 57.81 & $+1.96\times10^{-6}$ \\
$(-3,-1]$ & 1,829 & 62.99 & 39.97 & 47.02 & $+6.92\times10^{-5}$ \\
$(-1,0]$ & 923 & 91.22 & 46.91 & 47.89 & $-2.36\times10^{-4}$ \\
$(0,1]$ & 1,094 & 97.99 & 57.59 & 57.59 & $-1.59\times10^{-3}$ \\
$(1,3]$ & 187 & 98.40 & 59.36 & 59.89 & $-5.72\times10^{-3}$ \\
$u>3$ & 13 & 92.31 & 53.85 & 61.54 & $-2.74\times10^{-2}$ \\
\midrule
All & 5,115 & 71.95 & 44.56 & 52.20 & $-6.36\times10^{-4}$ \\
\bottomrule
\end{tabular}
\end{table*}

Table~\ref{tab:app_adamw_step} shows that mean safety-loss
reductions grow with risk above the boundary region, and 124
of 160 batches have a decrease in mean safety loss. Per-scene
sign agreement is 52.20\% (10,000-replicate batch bootstrap 95\% CI
[50.40, 53.94]), compared with 55.44\% for always predicting
an increase. Using the measured trajectory displacement
$\Delta\hat\tau$ in the first-order term
$g_s^\top\Delta\hat\tau$ gives 99.73\% sign agreement.
Thus, the trajectory-gradient diagnostic characterizes the
supervision direction rather than predicting individual
parameter-induced trajectory changes.

\subsection{Effects of Local Gradient Desaturation}
\label{app:local_desaturation}

\begin{figure*}[!t]
    \centering
    \includegraphics[width=0.98\textwidth]
        {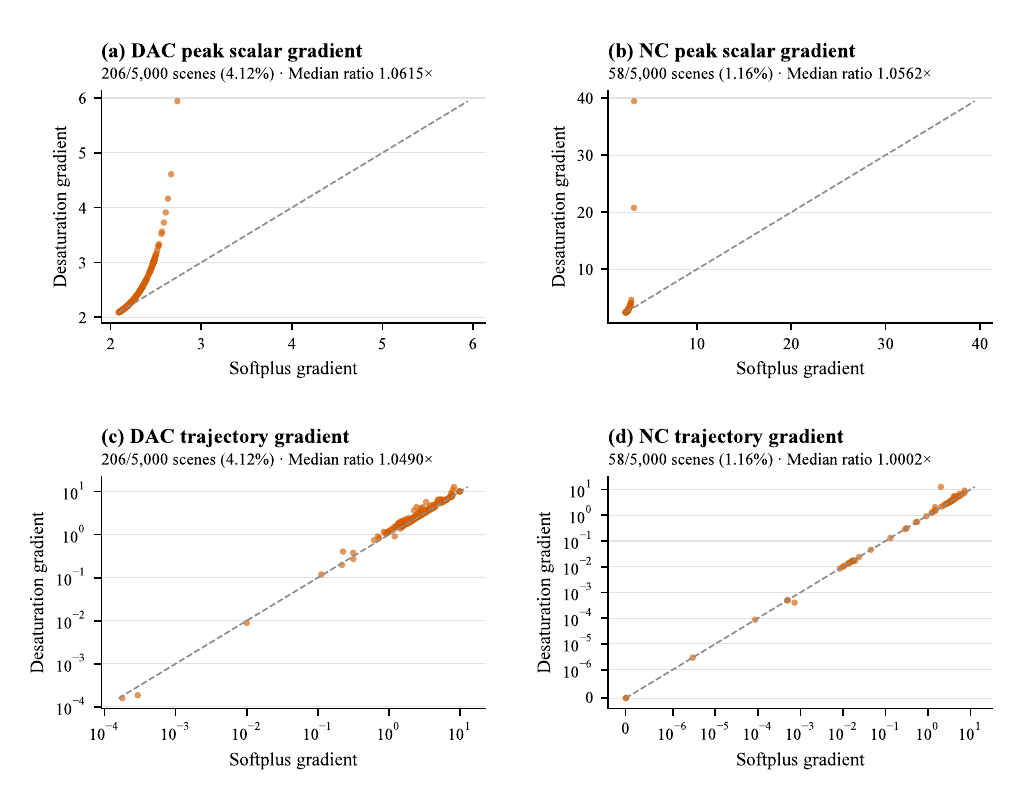}
    \caption{
    Paired gradient comparisons between Softplus and
    Local Gradient Desaturation on the scenes that
    trigger the intervention.
    (a,b) Peak scalar gradients for DAC and NC.
    (c,d) Complete trajectory gradient norms.
    The dashed diagonal denotes equality.
    The annotations report the intervention coverage
    and median paired gradient ratios.
    }
    \label{fig:app_gradient_desaturation}
\end{figure*}

Local Gradient Desaturation provides a targeted
intervention of the activation behavior in high-risk
regions while preserving the original activation below
the intervention threshold.

For safety component $i$, the set of scenes that
trigger the intervention is
\begin{equation}
    \mathcal D_i^{\mathrm{trigger}}
    =
    \left\{
    x:\max_k u_{i,k}(x)>1
    \right\},
    \label{eq:app_intervention_set}
\end{equation}
where $u_{i,k}(x)$ denotes a local normalized risk
within scene $x$.

Among the 5,000 analyzed scenes, the intervention is
triggered in 206 DAC scenes and 58 NC scenes,
corresponding to coverage rates of 4.12\% and
1.16\%, respectively.

Figure~\ref{fig:app_gradient_desaturation} presents
paired peak scalar gradients and complete trajectory
gradient norms under identical predictions.

For DAC, the median paired peak scalar gradient
ratio is 1.0615, and the corresponding median
trajectory gradient ratio is 1.0490.
For NC, these ratios are 1.0562 and 1.0002,
respectively.

The different changes in scalar and trajectory
gradients reflect the role of physical risk geometry
and aggregation in propagating local gradient
interventions. In particular, several high-risk
observations exhibit substantial scalar gradient
increases, whereas the complete trajectory gradients
of most NC observations remain close to their
original magnitudes.

These results characterize both the coverage and
the strength of the local intervention under actual
driving data.

\subsection{Scene-Level Effects of Gradient Desaturation}
\label{app:desaturation_performance}

\begin{figure*}[!t]
    \centering
    \includegraphics[width=\textwidth]
        {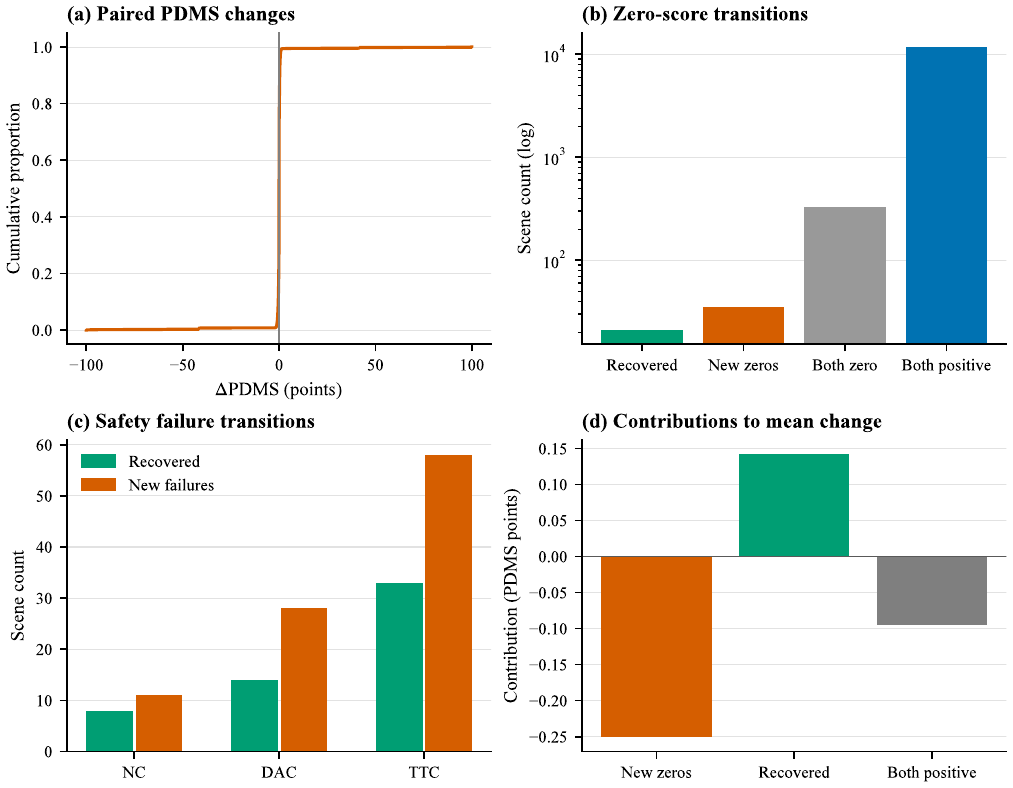}
    \caption{
    Scene-level effects of Local Gradient Desaturation
    on the complete NavTest set.
    (a) Cumulative distribution of paired PDMS changes.
    (b) Zero-score scene transitions.
    (c) Recovered and newly introduced zero-valued
    safety outcomes.
    (d) Contributions of different scene groups to
    the mean PDMS change.
    All changes are computed as Desaturation minus
    Softplus.
    }
    \label{fig:app_desaturation_performance}
\end{figure*}

We further compare the trained Softplus and
Desaturation models under identical initialization,
expert supervision, safety coefficients, and
training budgets.

As shown in Table~\ref{tab:app_desaturation_scores},
Desaturation reduces PDMS from 92.2628 to 92.0591
(paired log-cluster bootstrap difference of $0.2036$ in
favor of Softplus, 95\% CI [0.0620, 0.3507];
Appendix~\ref{app:factorial}).
The number of zero-score scenes increases from 347
to 361, together with an increase in the number of
scenes below the PDMS thresholds of 50 and 80.

\begin{table}[!t]
    \centering
    \caption{Driving performance under local gradient
    desaturation on NavTest.}
    \label{tab:app_desaturation_scores}
    \small
    \setlength{\tabcolsep}{4pt}
    \renewcommand{\arraystretch}{1.10}
    \begin{tabular}{lcc}
        \toprule
        Metric & Softplus & Desaturation \\
        \midrule
        PDMS $\uparrow$
        & \textbf{92.2628} & 92.0591 \\
        Zero-score scenes $\downarrow$
        & \textbf{347} & 361 \\
        PDMS below 50 $\downarrow$
        & \textbf{370} & 387 \\
        PDMS below 80 $\downarrow$
        & \textbf{844} & 877 \\
        \bottomrule
    \end{tabular}
\end{table}

To characterize the sources of the performance change,
we partition the test scenes into newly introduced
zero-score scenes, recovered scenes, scenes that
remain at zero, and scenes that remain nonzero.

Let $S_x^{\mathrm{soft}}$ and
$S_x^{\mathrm{desat}}$ denote the PDMS values of the
two models on scene $x$. The contribution of a scene
subset $\mathcal G$ to the overall mean change is
\begin{equation}
    \Delta_{\mathcal G}
    =
    \frac{1}{|\mathcal D_{\mathrm{test}}|}
    \sum_{x\in\mathcal G}
    \left(
        S_x^{\mathrm{desat}}
        -
        S_x^{\mathrm{soft}}
    \right).
    \label{eq:app_pdms_decomposition}
\end{equation}

Since the four subsets form a partition of
$\mathcal D_{\mathrm{test}}$, their contributions sum
to the overall mean PDMS difference.

\begin{table*}[!t]
    \centering
    \caption{Decomposition of the mean PDMS change
    induced by Local Gradient Desaturation.}
    \label{tab:app_desaturation_decomposition}
    \small
    \setlength{\tabcolsep}{12pt}
    \renewcommand{\arraystretch}{1.10}
    \begin{tabular}{lrc}
        \toprule
        Scene category
        & Number of scenes
        & Contribution to mean PDMS change \\
        \midrule
        Newly introduced zero-score scenes
        & 35 & $-0.250920$ \\
        Recovered zero-score scenes
        & 21 & $+0.141911$ \\
        Both zero
        & 326 & $0$ \\
        Both nonzero
        & 11,764 & $-0.094638$ \\
        \midrule
        Total
        & 12,146 & $-0.203647$ \\
        \bottomrule
    \end{tabular}
\end{table*}

Table~\ref{tab:app_desaturation_decomposition} shows
that transitions into and out of zero-score states
jointly account for a net PDMS decrease of approximately
0.1090 points, corresponding to 53.5\% of the total
decrease. The remaining difference originates from
scenes in which both models retain nonzero scores.

\begin{table}[!t]
    \centering
    \caption{Transitions of zero-valued safety outcomes
    under Local Gradient Desaturation.}
    \label{tab:app_desaturation_failures}
    \small
    \setlength{\tabcolsep}{6pt}
    \renewcommand{\arraystretch}{1.10}
    \begin{tabular}{lcc}
        \toprule
        Safety metric & Recovered & New failures \\
        \midrule
        NC  & 8  & 11 \\
        DAC & 14 & 28 \\
        TTC & 33 & 58 \\
        \bottomrule
    \end{tabular}
\end{table}

The safety transitions in
Table~\ref{tab:app_desaturation_failures} reveal additional
zero-valued outcomes across NC, DAC, and TTC.
Figure~\ref{fig:app_desaturation_performance} provides
the corresponding scene-level distributions.

Together with the paired gradient analysis, these
results support controlled gradient activation in
physical safety supervision. Modifying the high-risk
activation behavior changes the learned driving
policy and increases safety-critical failures under
the evaluated training configuration.

\section{Analysis of Near-Optimal Expert Selection}
\label{app:expert_analysis}

\subsection{Distribution of Near-Optimal Trajectory Sets}
\label{app:expert_set_distribution}

\begin{figure*}[!t]
    \centering
    \includegraphics[width=0.94\textwidth]
        {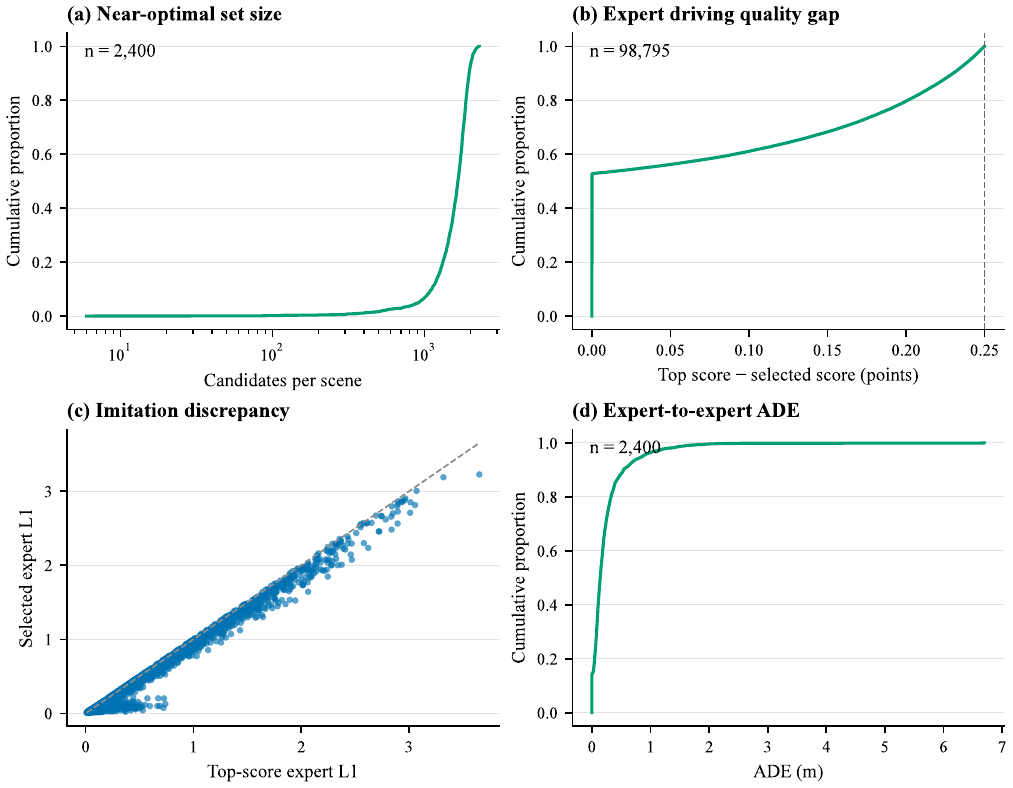}
    \caption{
    Statistical analysis of near-optimal expert selection.
    (a) Distribution of near-optimal candidate set sizes
    on 2,400 audited NavTrain scenes.
    (b) Driving quality gaps on the 98,795 scenes with
    valid near-optimal experts.
    (c) Paired imitation discrepancies relative to the
    initial planner.
    (d) Geometric differences between the highest-score
    and selected experts, measured by ADE.
    }
    \label{fig:app_expert_statistics}
\end{figure*}

Near-optimal expert selection relies on the availability
of high-quality candidate trajectories. We examine
the candidate sets on 2,400 audited NavTrain scenes
and analyze expert quality across all 98,795 scenes
with valid near-optimal expert replacements.

As shown in Figure~\ref{fig:app_expert_statistics}(a),
the median number of candidates satisfying the
near-optimal quality constraint is 1,659.

The availability of multiple high-quality trajectories
provides a structured selection space in which
supervision compatibility can be considered alongside
driving quality. The admissible candidates can exhibit
different spatial and temporal driving behaviors
despite their similar evaluation scores.

\subsection{Expert Quality and Supervision Compatibility}
\label{app:expert_compatibility}

We compare the highest-score and selected experts in
terms of driving quality and their discrepancies
relative to the initial planner.

The driving quality gap is defined as
\begin{equation}
    \Delta S_x
    =
    S_x(\tau_{\max})
    -
    S_x(\tau_\delta^*).
    \label{eq:app_expert_quality_gap}
\end{equation}

For nonzero highest-score expert discrepancies, the
relative reduction in imitation discrepancy is
\begin{equation}
    r_x
    =
    \frac{
        D(\tau_{\max},\hat\tau_0)
        -
        D(\tau_\delta^*,\hat\tau_0)
    }{
        D(\tau_{\max},\hat\tau_0)
    }.
    \label{eq:app_expert_relative_reduction}
\end{equation}

\begin{table*}[!t]
    \centering
    \caption{Comparison of supervision compatibility
    and driving quality between the highest-score
    and near-optimal experts. Relative reductions
    are computed scene-wise before aggregation.}
    \label{tab:app_expert_comparison}
    \small
    \setlength{\tabcolsep}{12pt}
    \renewcommand{\arraystretch}{1.12}
    \begin{tabular}{lcc}
        \toprule
        Metric
        & 2,400 audited scenes
        & 98,795 valid scenes \\
        \midrule
        Highest-score expert mean L1
        & 0.6016 & 0.5963 \\
        Near-optimal expert mean L1
        & \textbf{0.5392} & \textbf{0.5331} \\
        Mean relative L1 reduction
        & 19.56\% & 20.16\% \\
        Median relative L1 reduction
        & 9.51\% & 9.42\% \\
        Scenes with reduced L1
        & 2,055 & 84,656 \\
        Scenes with increased L1
        & 0 & 0 \\
        Mean PDMS quality gap
        & 0.0787 & 0.0802 \\
        \bottomrule
    \end{tabular}
\end{table*}

As summarized in Table~\ref{tab:app_expert_comparison},
near-optimal expert selection reduces the initial
imitation discrepancy in 84,656 of the 98,795 valid
scenes, corresponding to 85.69\% of the expert
replacements.

The mean scene-wise relative discrepancy reduction
is 20.16\%, with an average driving quality gap of
only 0.0802 PDMS points. Furthermore, 52,180 scenes
(52.82\%) retain the same driving quality as their
highest-score experts.

Figure~\ref{fig:app_expert_statistics}(b,c) illustrates
the quality gap distribution and the paired
imitation discrepancies.

To characterize the geometric differences between the
two experts, we additionally compute
\begin{equation}
    \operatorname{ADE}
    (\tau_{\max},\tau_\delta^*)
    =
    \frac1T
    \sum_{t=1}^{T}
    \left\|
        p_t^{\max}
        -
        p_t^\delta
    \right\|_2.
    \label{eq:app_expert_ade}
\end{equation}

The median expert-to-expert ADE is 0.142 m on the
2,400 audited scenes, indicating that improved
supervision compatibility can often be obtained
through relatively small geometric adjustments.

The highest-score and selected experts achieve
mean EP values of 99.984 and 99.795, respectively.
These statistics complement Eq.~\eqref{eq:app_score_progress_bound}:
compatibility matching retains high measured progress quality
while reducing initial trajectory discrepancy.
Relative to random near-optimal selection, the trained
compatibility-based planner improves NC, DAC, and TTC,
while random selection yields slightly higher EP.

These observations empirically illustrate the
quality--compatibility relationship established by
the near-optimal selection rule: a bounded quality
tolerance provides additional flexibility to reduce
the initial imitation discrepancy.

\subsection{Exploration of Direct Scalar Progress Supervision}
\label{app:scalar_progress_exploration}

Before introducing near-optimal targets, we explored the terminal
progress proxy in Eq.~\eqref{eq:app_endpoint_progress} by adding
$\lambda_P\mathcal L_P$ to human-expert imitation and the three
Stage I safety penalties. We report the common epoch-2 checkpoint
on all 12,146 NavTest scenes in Table~\ref{tab:app_direct_progress}.
The three runs share the 90.4278 PDMS initialization, seed 20261202,
AdamW, batch size 32, three-epoch cosine schedule ($10^{-5}$ to
$10^{-6}$), and safety coefficients $(0.27520878,0.16261317,0.00093331)$
for DAC, NC and TTC. The higher-weight run has two complete epochs.
The weights are obtained from a gradient calibration on 2,048 scenes
by multiplying the ratio of median gradient norms (3.68988) over the 1,285 active
valid samples by 0.04 or 0.16; norms use the coordinate scaling
$(1,1,2)$ (divide the respective gradient components by these values).

\begin{table}[!htbp]
 \centering\small
 \caption{Historical Stage I exploration of terminal progress
 supervision at epoch 2. Metrics are on the 100-point scale.}
 \label{tab:app_direct_progress}
 \setlength{\tabcolsep}{2.6pt}
 \begin{tabular}{@{}rrrrrrr@{}}
 \toprule
 $\lambda_P$ & NC & DAC & TTC & EP & PDMS & Zero\\
 \midrule
 0 &99.14&98.68&96.46&84.87&91.39&254\\
 0.1476&99.05&98.63&96.23&85.06&91.33&269\\
 0.5904&98.92&98.54&95.13&85.77&91.10&296\\
 \bottomrule
 \end{tabular}
\end{table}

The two scalar weights raise EP by 0.19 and 0.90 points relative
to safety-only training, with PDMS changes of $-0.06$ and $-0.29$
and 15 and 42 additional zero-score scenes, respectively. This
motivated exploring a structured progress target. These Stage I
comparisons use the human targets and shared Stage I recipe;
Stage II uses different initialization and safety weights.

\subsection{Extended Imitation of Highest-Scoring Experts}
\label{app:extended_highscore_il}

In an earlier experiment, we fine-tuned the 90.4278 PDMS
planner using only trajectory-length-weighted imitation of the
highest-scoring DriveSTA candidate in each eligible scene. The
99-point PDMS threshold replaces 98,795 training targets and
retains the human target in 2,133 fallback scenes. All explicit
DAC, NC, TTC and EP loss coefficients are zero. Training uses
AdamW with batch size 32 in three successive segments: epochs
1--2 with learning rates from $10^{-5}$ to $10^{-6}$, epochs
3--5 from $10^{-6}$ to $10^{-7}$, and epochs 6--8 from
$10^{-7}$ to $10^{-8}$.

\begin{table}[!htbp]
 \centering\small
 \caption{Historical extended pure imitation of highest-scoring
 experts on NavTest. Epoch 0 denotes the initialization. Metrics
 use the 100-point scale; Zero counts zero-score scenes.}
 \label{tab:app_highscore_il}
 \setlength{\tabcolsep}{2.1pt}
 \begin{tabular}{@{}rrrrrrr@{}}
 \toprule
 Epoch & PDMS & NC & DAC & TTC & EP & Zero\\
 \midrule
0 & 90.4278 & 99.07 & 97.71 & 96.36 & 84.06 & 377\\
1 & 86.9398 & 96.89 & 94.90 & 89.95 & 86.69 & 971\\
2 & 88.2303 & 97.35 & 95.26 & 91.25 & 87.85 & 872\\
3 & 87.7984 & 97.07 & 95.32 & 90.41 & 87.75 & 898\\
4 & 88.0588 & 97.31 & 95.16 & 91.08 & 87.83 & 888\\
5 & 88.1601 & 97.49 & 95.03 & 91.56 & 87.73 & 884\\
6 & 88.2676 & 97.43 & 95.23 & 91.32 & 87.95 & 866\\
7 & 88.1689 & 97.44 & 95.11 & 91.36 & 87.86 & 879\\
8 & 88.1088 & 97.44 & 95.04 & 91.40 & 87.78 & 888\\
 \bottomrule
 \end{tabular}
\end{table}

Table~\ref{tab:app_highscore_il} shows that EP increases relative
 to initialization in every fine-tuning epoch, while PDMS, NC,
 DAC and TTC remain below their initial values. At epoch 8,
 EP is 87.78 versus 84.06 initially, and the zero-score count
 is 888 versus 377. Continued imitation under this learning-rate
 schedule does not recover initial safety performance. Together
 with the matched near-optimal imitation ablation in
 Table~\ref{tab:safety_ablation}, this provides complementary
 evidence that high-scoring trajectory supervision alone need not
 preserve evaluated safety. This earlier run differs from the
 Stage II comparisons in initialization, target selection and
 training schedule; the matched interaction estimate remains
 that of Table~\ref{tab:safety_ablation}.

\subsection{Visualization of Expert Selection}
\label{app:expert_visualization}

\begin{figure*}[!t]
    \centering
    \includegraphics[width=0.95\textwidth]
        {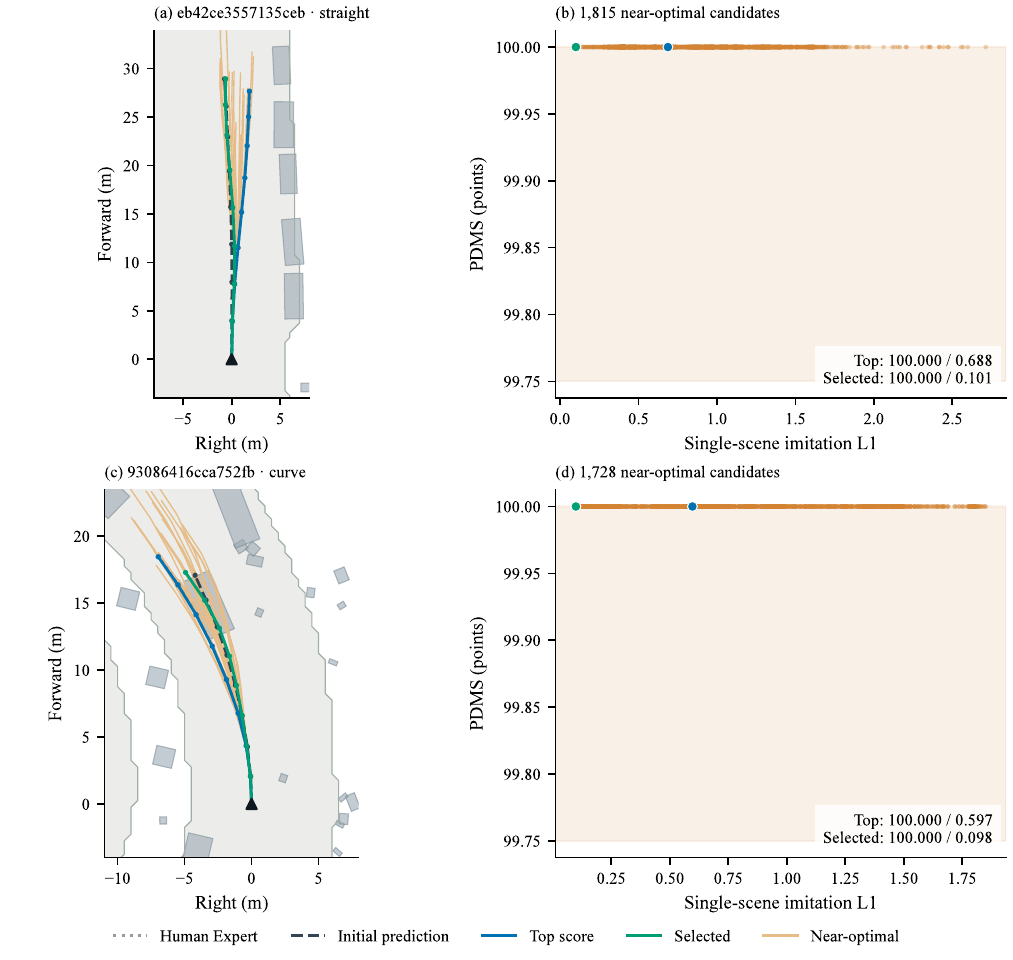}
    \caption{
    Near-optimal expert selection in straight and
    curved driving scenarios.
    Each row shows candidate trajectories in BEV
    and their driving quality versus imitation
    discrepancy distribution.
    The shaded region denotes the admissible
    near-optimal quality interval.
    The highest-score and selected experts retain
    identical PDMS values while exhibiting different
    imitation discrepancies.
    }
    \label{fig:app_expert_visualization_01}
\end{figure*}

\begin{figure*}[!t]
    \centering
    \includegraphics[width=0.96\textwidth]
        {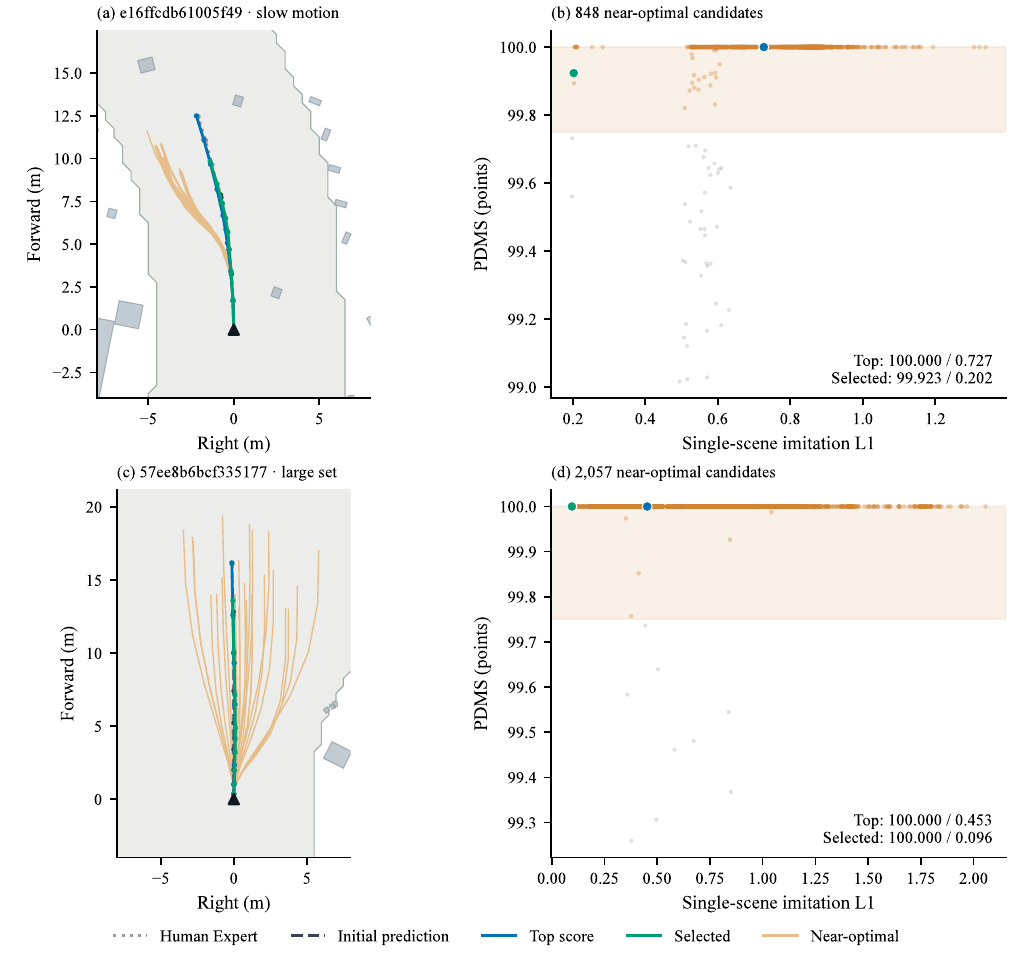}
    \caption{
    Additional examples of near-optimal expert
    selection in a low-speed scenario and a scenario
    with a large admissible candidate set.
    The selected experts achieve smaller discrepancies
    relative to the initial prediction while satisfying
    the driving quality constraint.
    }
    \label{fig:app_expert_visualization_02}
\end{figure*}

Figures~\ref{fig:app_expert_visualization_01}
and~\ref{fig:app_expert_visualization_02} visualize
four representative NavTrain scenes with different
trajectory geometries and candidate-set characteristics.

For each scene, we display the human expert, initial
planner prediction, highest-score expert, selected
near-optimal expert, and a subset of the admissible
candidate trajectories. The corresponding candidate
score--discrepancy distribution illustrates the
selection rule in the joint space of driving quality
and supervision compatibility.

In the straight and curved driving scenarios, the
near-optimal sets contain 1,815 and 1,728 candidates,
respectively. The selected experts retain the
highest PDMS of 100 while reducing the imitation
discrepancy from 0.688 to 0.101 and from 0.597
to 0.098.

The low-speed scenario in
Figure~\ref{fig:app_expert_visualization_02} illustrates
the role of the quality tolerance. The selected
expert incurs a quality gap of 0.077 points while
reducing the imitation discrepancy from 0.727 to
0.202.

In the scene containing 2,057 near-optimal candidates,
the selected expert again retains a PDMS of 100,
with its discrepancy reduced from 0.453 to 0.096.

These examples illustrate how the geometric diversity
of high-quality candidates enables supervision
targets that are more compatible with the initial
planner's predicted behavior.

\section{Scene-Level Performance Analysis}
\label{app:scene_performance}

\subsection{Distribution of Driving Performance}
\label{app:performance_distribution}

\begin{figure*}[!t]
    \centering
    \includegraphics[width=0.95\textwidth]
        {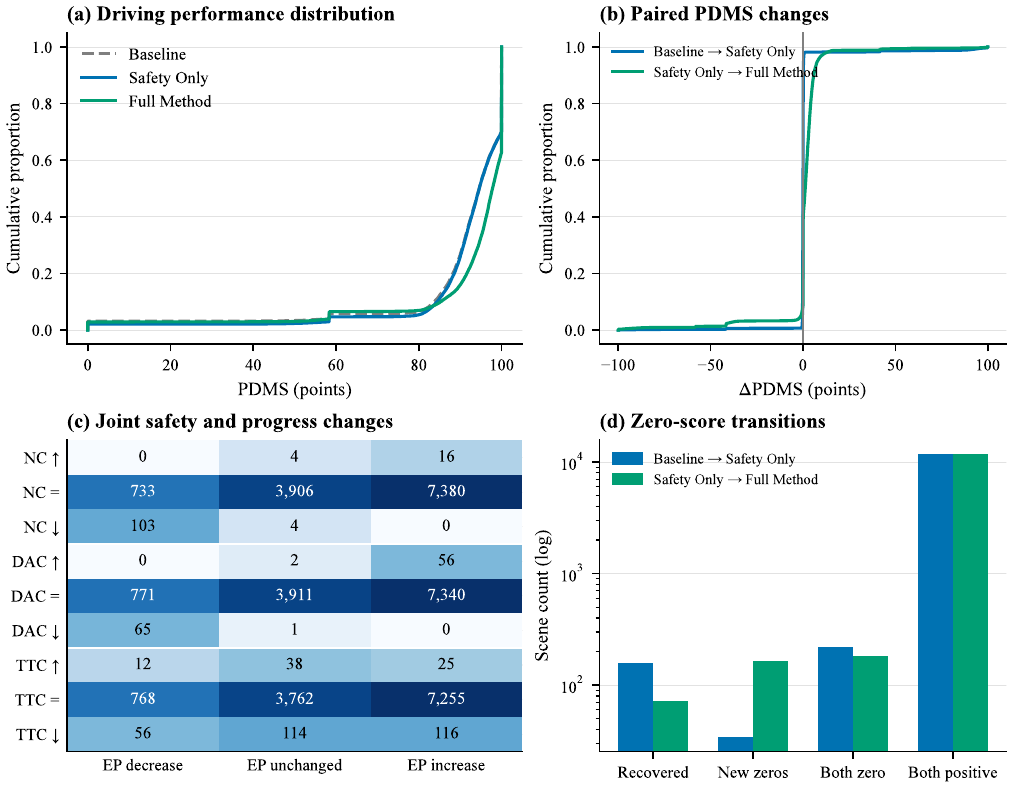}
    \caption{
    Scene-level driving performance on the complete
    NavTest set.
    (a) Cumulative PDMS distributions.
    (b) Paired PDMS changes across the two training
    stages.
    (c) Joint changes in safety metrics and ego
    progress from Safety Only to the complete method.
    (d) Zero-score transitions across the two stages.
    }
    \label{fig:app_scene_performance}
\end{figure*}

We further investigate the effects of the two-stage
training procedure through paired scene-level
comparisons on all 12,146 NavTest scenes.

Table~\ref{tab:app_performance_distribution}
summarizes the overall evaluation metrics and
low-score scene counts for the original planner,
Safety Only, and the complete method.

\begin{table*}[!t]
    \centering
    \caption{Driving performance and low-score scene
    counts across training stages.}
    \label{tab:app_performance_distribution}
    \small
    \setlength{\tabcolsep}{9pt}
    \renewcommand{\arraystretch}{1.10}
    \begin{tabular}{lccc}
        \toprule
        Metric & Baseline & Safety Only & Full Method \\
        \midrule
        PDMS $\uparrow$
        & 90.4278 & 91.3940 & \textbf{92.2628} \\
        NC $\uparrow$
        & 99.0738 & \textbf{99.1355} & 98.4275 \\
        DAC $\uparrow$
        & 97.7112 & \textbf{98.6827} & 98.6168 \\
        TTC $\uparrow$
        & 96.3609 & \textbf{96.4597} & 94.7225 \\
        EP $\uparrow$
        & 84.0637 & 84.8698 & \textbf{89.1174} \\
        \midrule
        Zero-score scenes $\downarrow$
        & 377 & \textbf{254} & 347 \\
        PDMS below 50 $\downarrow$
        & 407 & \textbf{284} & 370 \\
        PDMS below 80 $\downarrow$
        & 795 & \textbf{658} & 844 \\
        \bottomrule
    \end{tabular}
\end{table*}

Stage I improves the overall PDMS from 90.4278 to
91.3940 and reduces the number of zero-score scenes
from 377 to 254. Stage II further increases PDMS to
92.2628, with an EP improvement from 84.8698 to
89.1174.

\begin{table*}[!t]
    \centering
    \caption{Paired scene-level PDMS changes across
    the two training stages.}
    \label{tab:app_paired_performance}
    \small
    \setlength{\tabcolsep}{8pt}
    \renewcommand{\arraystretch}{1.10}
    \begin{tabular}{lrrrr}
        \toprule
        Transition
        & Improved
        & Unchanged
        & Declined
        & Mean gain \\
        \midrule
        Baseline $\rightarrow$ Safety Only
        & 2,620 & 3,979 & 5,547 & $+0.9662$ \\
        Safety Only $\rightarrow$ Full Method
        & 7,331 & 3,763 & 1,052 & $+0.8688$ \\
        \bottomrule
    \end{tabular}
\end{table*}

The paired comparisons in
Table~\ref{tab:app_paired_performance} reveal
different improvement patterns across the two
stages. Stage I achieves a positive mean gain
together with a substantial reduction in low-score
and zero-score scenes.

Stage II produces a broader scene-level improvement,
with 7,331 scenes achieving higher PDMS, corresponding
to 60.36\% of NavTest.

The cumulative distributions and paired differences
in Figure~\ref{fig:app_scene_performance}(a,b)
further illustrate these complementary performance
changes.

\subsection{Joint Changes in Safety and Progress}
\label{app:joint_changes}

To examine the relationship between safety and driving
progress, we analyze paired changes in NC, DAC, TTC,
and EP from Safety Only to the complete method.

For an evaluation metric $M$, define
\begin{equation}
    \Delta M_x
    =
    M_x^{\mathrm{full}}
    -
    M_x^{\mathrm{safety}}.
    \label{eq:app_metric_change}
\end{equation}

Scene-level changes are categorized into increases,
unchanged outcomes, and decreases, using a numerical
comparison tolerance of $10^{-9}$.

Figure~\ref{fig:app_scene_performance}(c) presents
the joint changes between each safety metric and
ego progress.

\begin{table*}[!t]
    \centering
    \caption{Joint changes in safety, progress, and
    overall driving performance from Safety Only
    to the complete method. All proportions are
    computed over 12,146 NavTest scenes.}
    \label{tab:app_joint_safety_progress}
    \small
    \setlength{\tabcolsep}{9pt}
    \renewcommand{\arraystretch}{1.12}
    \begin{tabular}{lrr}
        \toprule
        Condition & Scenes & Proportion \\
        \midrule
        NC non-decreasing and EP increasing
        & 7,396 & 60.89\% \\
        DAC non-decreasing and EP increasing
        & 7,396 & 60.89\% \\
        TTC non-decreasing and EP increasing
        & 7,280 & 59.94\% \\
        \midrule
        All three safety metrics non-decreasing
        and EP increasing
        & 7,280 & 59.94\% \\
        All three safety metrics non-decreasing
        and PDMS increasing
        & 7,328 & 60.33\% \\
        At least one safety metric decreasing
        and EP increasing
        & 116 & 0.96\% \\
        \bottomrule
    \end{tabular}
\end{table*}

In particular, 7,280 scenes jointly satisfy
\begin{equation}
\begin{aligned}
    \Delta\mathrm{NC}_x &\geq 0,\\
    \Delta\mathrm{DAC}_x &\geq 0,\\
    \Delta\mathrm{TTC}_x &\geq 0,\\
    \Delta\mathrm{EP}_x &>0,
\end{aligned}
\label{eq:app_joint_safety_condition}
\end{equation}
where the comparisons are evaluated using the stated
numerical tolerance.

These scenes account for 59.94\% of NavTest and
98.43\% of the scenes with improved ego progress.
Meanwhile, 116 scenes exhibit improved progress
together with a decrease in at least one of the
three safety metrics.

The joint statistics in
Table~\ref{tab:app_joint_safety_progress} demonstrate
that the progress improvements predominantly occur
in scenes where the evaluated safety metrics are
preserved or improved.

\paragraph{Zero-score transitions.}
We additionally examine changes in zero-score
outcomes across the two training stages.

\begin{table*}[!t]
    \centering
    \caption{Zero-score transitions across the two
    training stages.}
    \label{tab:app_zero_transitions}
    \small
    \setlength{\tabcolsep}{8pt}
    \renewcommand{\arraystretch}{1.10}
    \begin{tabular}{lrrrr}
        \toprule
        Transition
        & Recovered
        & New zeros
        & Both zero
        & Both nonzero \\
        \midrule
        Baseline $\rightarrow$ Safety Only
        & 157 & 34 & 220 & 11,735 \\
        Safety Only $\rightarrow$ Full Method
        & 72 & 165 & 182 & 11,727 \\
        \bottomrule
    \end{tabular}
\end{table*}

As shown in Table~\ref{tab:app_zero_transitions},
Stage I recovers 157 zero-score scenes while
introducing 34 new zero-score outcomes. Stage II
recovers 72 scenes and introduces 165 new zero-score
outcomes.


\subsection{Factorial Supervision Analysis}
\label{app:factorial}
All four runs share the Stage I checkpoint, optimizer,
Stage II training length and cosine schedule, seed, and
frozen modules.
The two human-supervised runs use the original target cache;
the near-optimal runs use the fixed selected target cache.
The safety-on runs use all three Stage II safety coefficients
and the safety-off runs set these coefficients to zero.
Table~\ref{tab:app_factorial} reports the complete metrics on
NavTest. Route progress is the unmasked projection distance
along the reference route after simulation, in meters.

\begin{table*}[!t]
\centering
\small
\caption{Matched Stage II factorial results on the 12,146 NavTest scenes.}
\label{tab:app_factorial}
\setlength{\tabcolsep}{5pt}
\begin{tabular}{lcrrrrrrrr}
\toprule
Expert & Safety & NC & DAC & TTC & EP & Comfort & PDMS & Route (m) & Zero \\
\midrule
Human & $\times$ & 99.06 & 97.22 & 96.30 & 83.64 & 99.95 & 89.95 & 20.12 & 437 \\
Human & $\checkmark$ & 99.04 & 98.86 & 96.14 & 84.71 & 99.97 & 91.26 & 20.04 & 244 \\
Near-optimal & $\times$ & 97.85 & 94.76 & 92.85 & 87.28 & 99.96 & 88.48 & 22.37 & 873 \\
Near-optimal & $\checkmark$ & 98.43 & 98.62 & 94.72 & 89.12 & 99.93 & 92.26 & 21.55 & 347 \\
\bottomrule
\end{tabular}
\end{table*}

Let $M(e,s)$ denote a metric under expert type $e$ and
safety supervision indicator $s\in\{0,1\}$. The interaction
is the difference of safety effects,
\begin{equation}
\begin{aligned}
 \Delta_{\mathrm{int}}={}&M(n,1)-M(n,0)\\
 &-M(h,1)+M(h,0),
\end{aligned}
\end{equation}
where $n$ and $h$ denote near-optimal and human experts.
For the factorial and desaturation comparisons, we align
scene tokens and draw 136 driving-log clusters with
replacement, repeating 10,000 times (seed 20261202).
Each replicate uses the scene-weighted mean of the paired
contrast; the 2.5th and 97.5th percentiles form the 95\%
interval. The intervals describe test-sample variation for
fixed trained models.

\begin{table*}[!t]
\centering
\footnotesize
\caption{Factorial contrasts with paired driving-log cluster bootstrap 95\% intervals.
Safety effects compare on minus off; expert effects compare near-optimal minus human.
Zero is expressed in percentage points.}
\label{tab:app_factorial_effects}
\setlength{\tabcolsep}{3pt}
\begin{tabular}{@{}lrrrrr@{}}
\toprule
Metric & \shortstack{Safety /\\human} & \shortstack{Safety /\\near-optimal} & \shortstack{Expert /\\safety off} & \shortstack{Expert /\\safety on} & Interaction \\
\midrule
PDMS & +1.31 [0.80, 1.89] & +3.78 [2.92, 4.70] & -1.46 [-2.23, -0.77] & +1.00 [0.64, 1.34] & +2.47 [1.76, 3.24] \\
NC & -0.02 [-0.17, 0.13] & +0.58 [0.34, 0.83] & -1.21 [-1.56, -0.88] & -0.62 [-0.88, -0.40] & +0.59 [0.36, 0.82] \\
DAC & +1.64 [1.13, 2.22] & +3.86 [2.84, 4.93] & -2.46 [-3.40, -1.61] & -0.24 [-0.41, -0.08] & +2.22 [1.40, 3.12] \\
TTC & -0.16 [-0.50, 0.14] & +1.88 [1.39, 2.36] & -3.46 [-4.06, -2.86] & -1.42 [-1.82, -1.03] & +2.04 [1.56, 2.52] \\
EP & +1.08 [0.62, 1.59] & +1.84 [1.03, 2.71] & +3.64 [2.82, 4.44] & +4.40 [3.86, 4.94] & +0.76 [0.09, 1.47] \\
Route (m) & -0.08 [-0.09, -0.07] & -0.82 [-1.04, -0.63] & +2.25 [1.93, 2.60] & +1.51 [1.36, 1.67] & -0.74 [-0.95, -0.56] \\
Zero (pp) & -1.59 [-2.20, -1.06] & -4.33 [-5.40, -3.35] & +3.59 [2.72, 4.55] & +0.85 [0.59, 1.14] & -2.74 [-3.66, -1.88] \\
Comfort & +0.02 [-0.03, 0.07] & -0.03 [-0.10, 0.03] & +0.01 [-0.04, 0.06] & -0.04 [-0.09, 0.00] & -0.05 [-0.12, 0.01] \\
\bottomrule
\end{tabular}
\end{table*}

The PDMS interaction is $+2.4661$ (95\% CI [1.7581,
3.2446]). The safety main effect is $+2.5463$ [1.9347,
3.2059] and the expert main effect is $-0.2319$ [-0.6806,
0.1793], averaging over the other factor. Near-optimal
supervision increases route progress with and without
physical safety penalties. Safety supervision yields larger
NC, DAC, and TTC gains and a larger zero-score reduction
under near-optimal supervision
(Table~\ref{tab:app_factorial_effects}).

\paragraph{Zero-score transition decomposition.}
For each expert type $e$, we pair the safety-off and safety-on
scores by scene token and partition the scenes by their zero-score
status before and after adding safety supervision. Let
$T_e$ denote a transition category. Its contribution is
\begin{equation}
 C_e(T)=\frac{1}{N}\sum_{j\in T_e}
 \bigl(S_{e,1,j}-S_{e,0,j}\bigr),
 \qquad N=12{,}146,
\end{equation}
where scores are in PDMS points. The category interaction is
$C_n(T)-C_h(T)$, and their sum equals $\Delta_{\mathrm{int}}$.
We use the same paired driving-log bootstrap as above.

\begin{table*}[!t]
\centering
\small
\caption{Decomposition of the safety effect and its interaction with
expert type. Contributions are PDMS points averaged over all test scenes;
intervals are paired driving-log cluster bootstrap 95\% CIs.}
\label{tab:app_factorial_zero_transitions}
\setlength{\tabcolsep}{4pt}
\begin{tabular}{@{}lrrrrr@{}}
\toprule
& \multicolumn{2}{c}{Human} & \multicolumn{2}{c}{Near-optimal} & \\
\cmidrule(lr){2-3}\cmidrule(lr){4-5}
Transition & Count & Contribution & Count & Contribution & Interaction \\
\midrule
Zero $\to$ nonzero & 260 & +1.953 [1.477, 2.504] & 608 & +4.506 [3.495, 5.587] & +2.552 [1.744, 3.432] \\
Nonzero $\to$ zero & 67 & -0.468 [-0.634, -0.320] & 82 & -0.585 [-0.766, -0.419] & -0.117 [-0.252, 0.012] \\
Zero $\to$ zero & 177 & 0 [0, 0] & 265 & 0 [0, 0] & 0 [0, 0] \\
Nonzero $\to$ nonzero & 11,642 & -0.172 [-0.295, -0.061] & 11,191 & -0.141 [-0.456, 0.151] & +0.031 [-0.252, 0.305] \\
\midrule
All & 12,146 & +1.313 [0.799, 1.887] & 12,146 & +3.779 [2.924, 4.705] & +2.466 [1.758, 3.245] \\
\bottomrule
\end{tabular}
\end{table*}

Safety supervision recovers 608 of 873 initial zero-score
scenes under near-optimal supervision and 260 of 437 under
human supervision, with similar mean recovered scores
(90.01 and 91.25). Net zero-score transitions contribute
$+2.4353$ PDMS (95\% CI [1.6191, 3.3144]), or 98.75\% of
the net interaction; the consistently nonzero category
contributes $+0.0308$ points (Table~\ref{tab:app_factorial_zero_transitions}).
The larger recovery count accompanies the larger initial
zero-score population under near-optimal supervision.

\subsection{Safety--Progress Pareto Analysis}
\label{app:pareto}

\begin{figure*}[!t]
    \centering
    \includegraphics[width=0.94\textwidth]
        {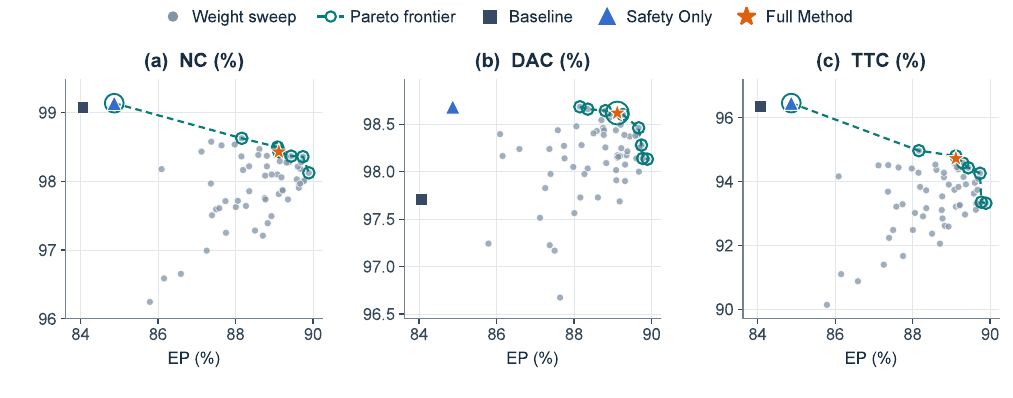}
    \caption{
        Pairwise safety--progress Pareto analysis under safety-weight
        sweeps. Each panel plots EP against one safety metric
        (NC, DAC, or TTC); the dashed curve denotes the corresponding
        pairwise Pareto frontier. Baseline, Safety Only, and Full
        Method are marked for reference.
    }
    \label{fig:safety_progress_pareto}
\end{figure*}

The sweep comprises 63 checkpoints across 13 Stage II
configurations (S0--S12), plus three reference operating
points. All sweep runs share the Stage I initialization,
near-optimal cache, and seed 20261202. DAC, NC, and TTC
weights range from 0.2752--1.6513, 0.20--1.20, and
0.0025--0.005, respectively. S0 uses three epochs with a
separate schedule; S1--S12 use five epochs. DAC and NC
are varied separately; S12 increases TTC relative to S1.
The full method uses the S5 weight configuration.
Of the 66 evaluated points, 18 are non-dominated jointly
in (EP, NC, DAC, TTC), including Safety Only and Full
Method. Figure~\ref{fig:safety_progress_pareto} shows the
three metric-specific frontiers.

\section{Qualitative Driving Analysis}
\label{app:qualitative}

We visualize 16 representative NavTest scenes to
illustrate the driving behaviors learned under
different supervision configurations. The comparisons
cover road compliance, collision avoidance, dynamic
safety, and the joint changes in safety and progress.

Each example contains the front-view observation,
scene-level evaluation metrics, and BEV trajectories
of the original planner (B), Safety Only (S), and
the complete method (F), together with the human
expert trajectory.

All predicted trajectories cover the same four-second
planning horizon. The BEV representations use the
corresponding scene geometry and traffic participants.

\subsection{Road Compliance}
\label{app:qualitative_dac}

\begin{figure*}[!tp]
    \centering
    \includegraphics[
        width=\textwidth,
        height=0.87\textheight,
        keepaspectratio
    ]{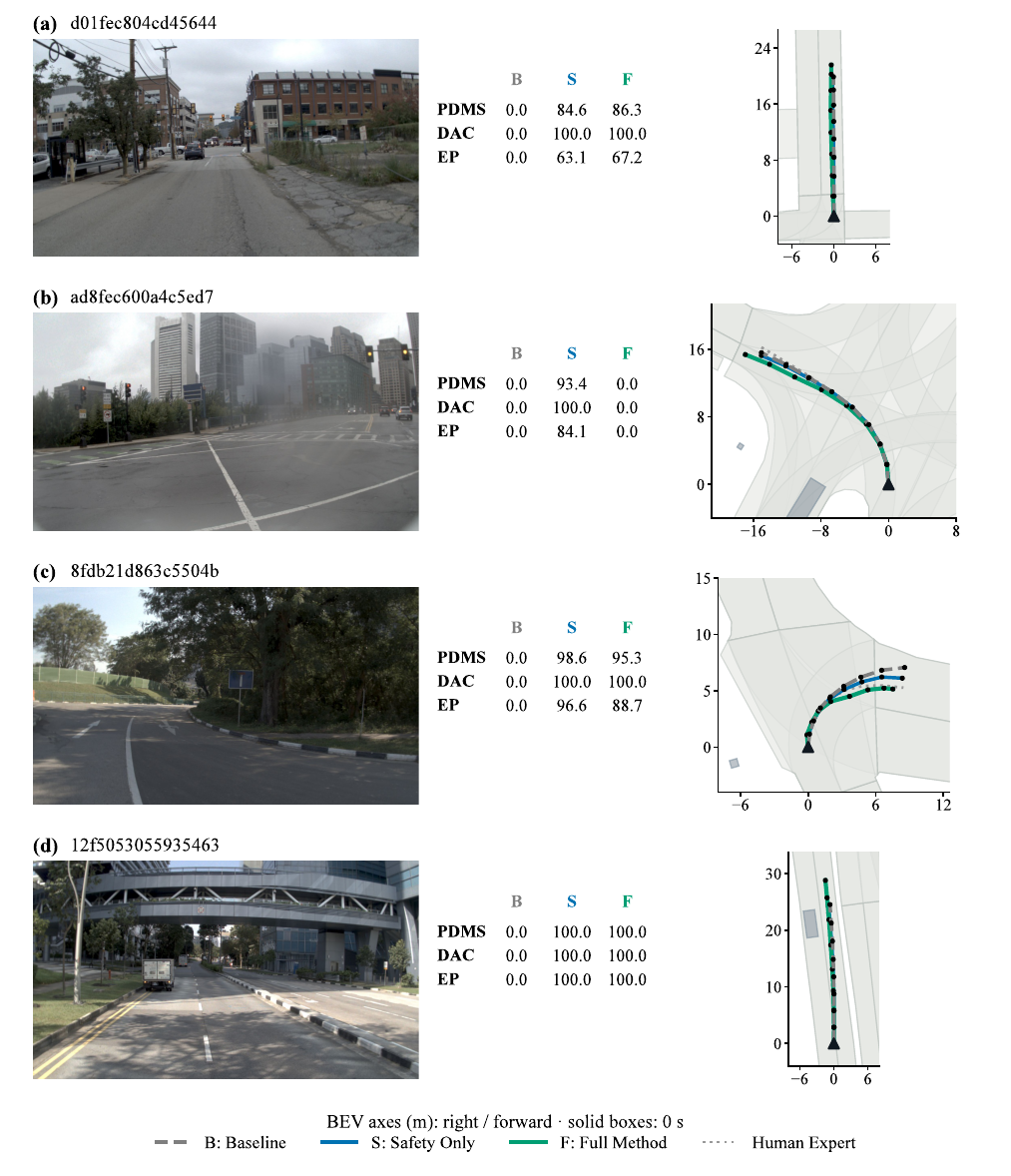}
    \caption{
    Qualitative road-compliance comparisons on four
    representative NavTest scenes.
    B, S, and F denote Baseline, Safety Only, and
    Full Method, respectively.
    All evaluation metrics are expressed on a
    100-point scale.
    The BEV trajectories illustrate the geometric
    relationship between the planned motions and
    the drivable area.
    }
    \label{fig:app_qualitative_dac}
\end{figure*}

Figure~\ref{fig:app_qualitative_dac} illustrates
road-compliance behavior across straight roads,
intersections, and curved road geometries.

In scenes (a) and (d), the original planner produces
zero DAC scores. Both safety-supervised models recover
the full road-compliance score and substantially
improve overall driving performance.

Scene (c) illustrates trajectory adjustments on a
curved road, where Safety Only and the complete
method both achieve a DAC of 100.

Scene (b) exhibits different responses across training
stages. Safety Only recovers road compliance, whereas
the subsequent trajectory adjustment of the complete
method introduces another road-compliance violation.

These examples illustrate the sensitivity of road
compliance to the relationship between vehicle
footprints and road boundaries, motivating continuous
geometric supervision of the predicted trajectory.

\subsection{Collision Avoidance}
\label{app:qualitative_nc}

\begin{figure*}[!tp]
    \centering
    \includegraphics[
        width=\textwidth,
        height=0.87\textheight,
        keepaspectratio
    ]{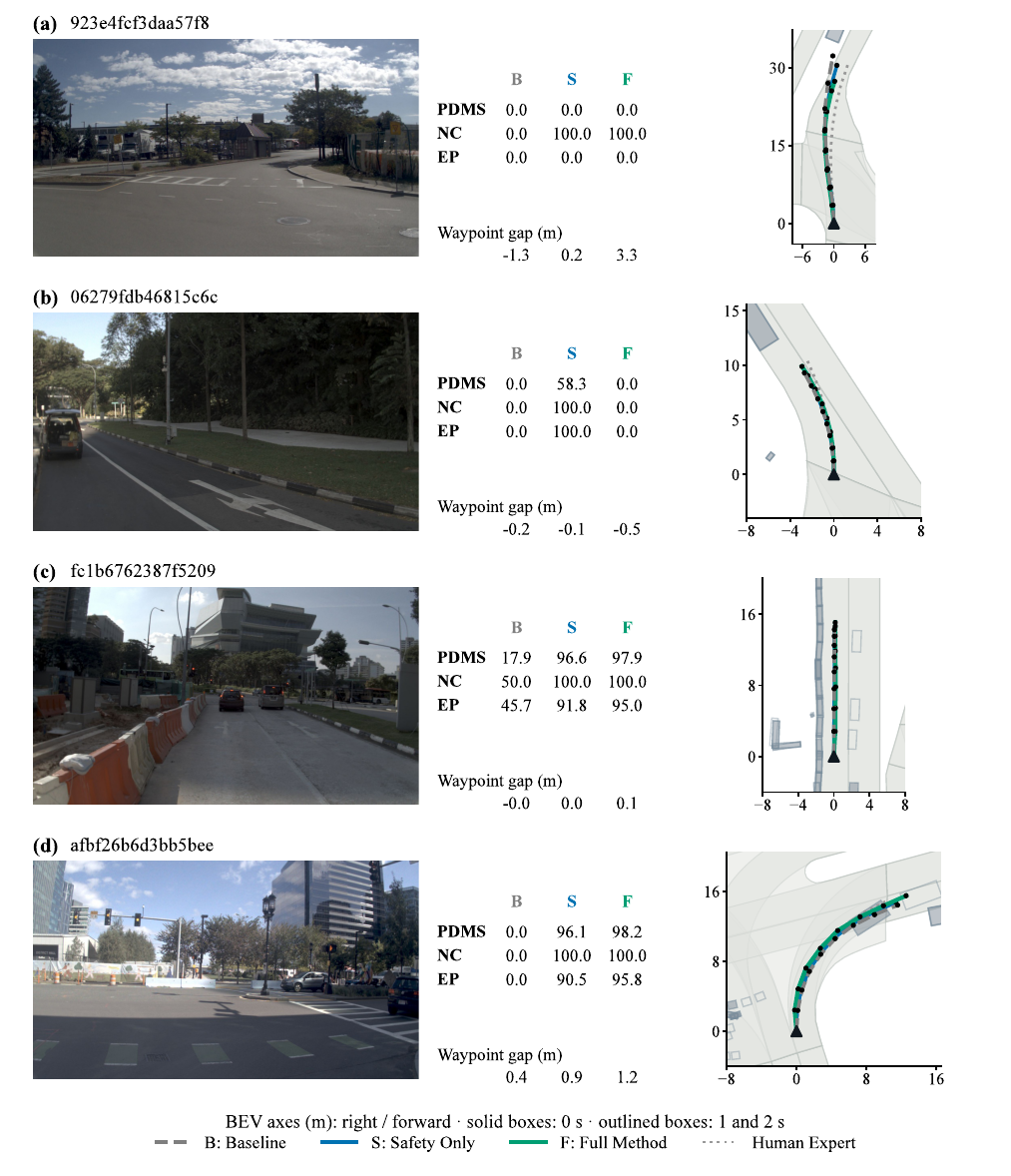}
    \caption{
    Qualitative collision-safety comparisons on four
    representative NavTest scenes.
    B, S, and F denote Baseline, Safety Only, and
    Full Method, respectively.
    The BEV representations include agent boxes at
    the indicated time steps and trajectory waypoint
    gaps for the compared methods.
    }
    \label{fig:app_qualitative_nc}
\end{figure*}

Figure~\ref{fig:app_qualitative_nc} presents driving
behaviors under interactions with surrounding agents.

In scene (a), explicit safety supervision restores
the NC score from 0 to 100, with increased spatial
clearance from the interacting agents. In scenes
(c) and (d), both safety-supervised models improve
collision safety and overall driving performance.

Scene (b) illustrates the sensitivity of collision
outcomes to small trajectory variations. Safety Only
recovers the NC score, while the complete method
produces a different interaction outcome.

The examples are consistent with the boundary-sensitive
nature of discrete safety evaluations: relatively
small changes in trajectory geometry can correspond
to substantially different collision-safety scores.
Continuous spatial margin penalties provide corrective
signals for such geometric variations during training.

\subsection{Dynamic Safety}
\label{app:qualitative_ttc}

\begin{figure*}[!tp]
    \centering
    \includegraphics[
        width=\textwidth,
        height=0.87\textheight,
        keepaspectratio
    ]{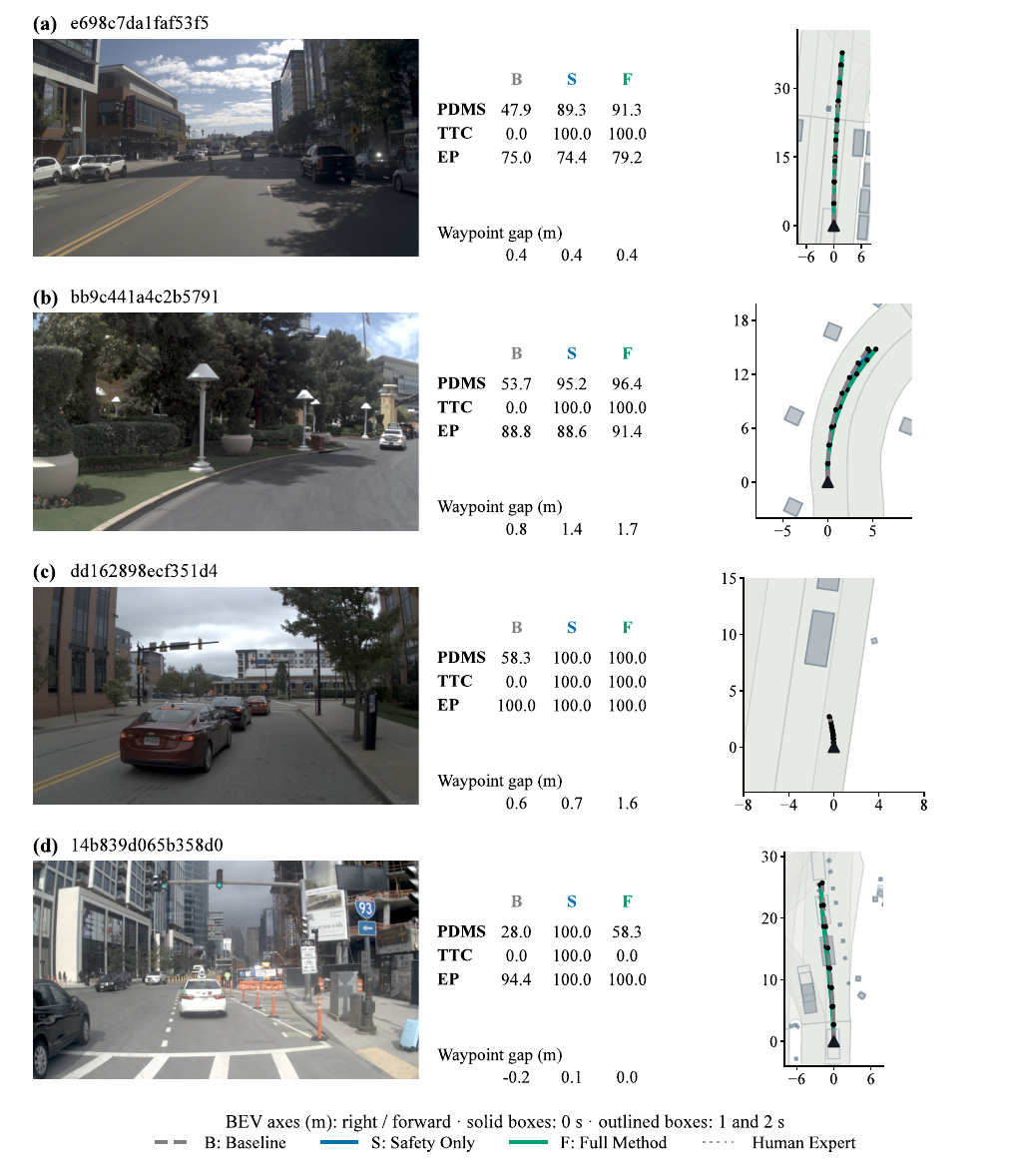}
    \caption{
    Qualitative dynamic-safety comparisons on four
    representative NavTest scenes.
    The compared trajectories and agent boxes
    illustrate different spatial and temporal
    interaction outcomes.
    TTC, EP, and overall PDMS are reported for
    Baseline, Safety Only, and Full Method.
    }
    \label{fig:app_qualitative_ttc}
\end{figure*}

Figure~\ref{fig:app_qualitative_ttc} illustrates
dynamic interactions involving surrounding traffic
and potential spatial conflicts.

In scenes (a), (b), and (c), Safety Only and the
complete method recover TTC from 0 to 100, together
with improved overall driving performance.

Scene (b) shows trajectories with similar overall
spatial shapes but different interaction outcomes.
The temporal behavior of the predicted motion and
its relationship with surrounding agents influence
the resulting dynamic safety evaluation.

Scene (d) illustrates an additional dynamic-safety
failure introduced by the complete method after
the recovery achieved by Safety Only.

These observations motivate the joint consideration
of closing speed, braking requirements, and potential
spatial conflicts in dynamic safety supervision.

\subsection{Safety and Progress}
\label{app:qualitative_safety_progress}

\begin{figure*}[!tp]
    \centering
    \includegraphics[
        width=\textwidth,
        height=0.87\textheight,
        keepaspectratio
    ]{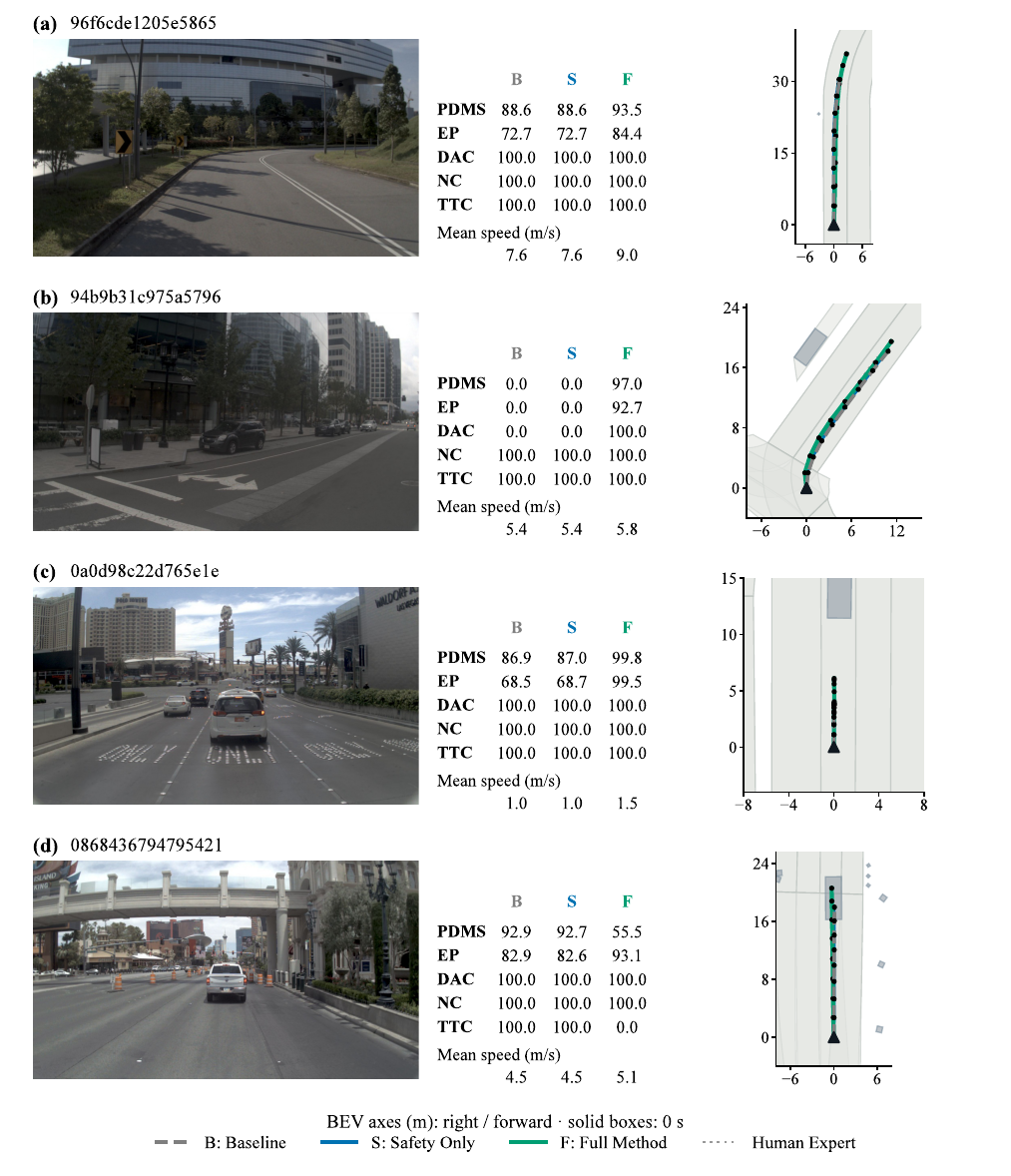}
    \caption{
    Qualitative analysis of safety and driving
    progress across the three supervision
    configurations.
    The scene-level metrics and mean trajectory
    speeds illustrate progress improvements,
    joint safety--progress improvements, and
    representative trade-offs under different
    traffic conditions.
    }
    \label{fig:app_qualitative_safety_progress}
\end{figure*}

Figure~\ref{fig:app_qualitative_safety_progress}
illustrates the changes in driving behavior
associated with the complete learning framework.

In scene (a), the complete method improves EP from
72.7 to 84.4 relative to Safety Only, while
preserving full NC, DAC, and TTC scores. The mean
predicted speed increases from 7.6 to 9.0 m/s.

Scene (c) illustrates progress improvement in a
low-speed traffic environment. EP increases from
68.7 to 99.5 while all three safety metrics remain
unchanged, resulting in a PDMS improvement from
87.0 to 99.8.

In scene (b), the complete method jointly recovers
road compliance and driving progress, increasing
PDMS from 0 to 97.0.

Scene (d) illustrates a safety--progress trade-off.
The complete method increases EP from 82.6 to
93.1, accompanied by a decrease in TTC.

Together with the scene-level statistics in
Section~\ref{app:joint_changes}, these examples
illustrate how explicit physical safety supervision
and near-optimal expert supervision shape the
learned driving behaviors across different traffic
conditions.

\section{Limitations}
\label{app:limitations}

This work focuses on joint safety and progress
learning in direct driving planners, with empirical
validation on NAVSIM. Future work will explore the
applicability of gradient-oriented safety supervision
and expert selection to diverse planning
architectures and interactive closed-loop driving
environments.
\end{document}